\documentclass[10pt,twocolumn,letterpaper]{article}
\usepackage{cvpr}
\usepackage{microtype}
\usepackage{multirow}
\usepackage{array}
\usepackage{placeins}
\usepackage{mathtools}
\newcommand{\method}{EvoGauss\xspace}
\newcommand{\sg}{\operatorname{sg}}
\newcommand{\softplus}{\operatorname{softplus}}
\newcommand{\pad}{\operatorname{pad}}
\definecolor{cvprblue}{rgb}{0.21,0.49,0.74}
\usepackage[breaklinks,colorlinks,allcolors=cvprblue]{hyperref}
\usepackage{bookmark}
\newcommand{\PaperTitle}{EvoGauss: A Multimodal Structured Gaussian Evolution World Model For Occupancy Forecasting and Planning}
\newcommand{\CodeURL}{https://github.com/EmiyaNing/EvoGauss}
\newcommand{\PaperAuthors}{Kanglin Ning, Xingtao Wang, Wenrui Li, Kaiyuan Dong, Yu Gong, Xiaopeng Fan}
\newcommand{\PaperAuthorBlock}{Kanglin Ning\quad Xingtao Wang\thanks{Corresponding author.}\quad Wenrui Li\quad
  Kaiyuan Dong\quad Yu Gong\quad Xiaopeng Fan\\
  Harbin Institute of Technology\\
  {\small\href{\CodeURL}{\texttt{github.com/EmiyaNing/EvoGauss}}}}
\def\confName{CVPR}
\def\confYear{2027}
\title{\PaperTitle}
\author{\PaperAuthorBlock}
\hypersetup{pdftitle={\PaperTitle},pdfauthor={\PaperAuthors},pdflang={en-US}}

\makeatletter
\newcommand{\SaveCVPRTitleCommands}{%
  \let\CVPRMakeTitle\maketitle
  \let\CVPRFormatTitle\@maketitle
  \let\CVPRThanks\thanks
}
\newcommand{\PrintSupplementTitle}{%
  \let\@maketitle\CVPRFormatTitle
  \let\thanks\CVPRThanks
  \def\@title{\PaperTitle\\Supplementary Material}%
  \def\@author{\PaperAuthorBlock}%
  \CVPRMakeTitle
  \thispagestyle{empty}%
}
\makeatother

\newenvironment{evidencefigure}{\par\medskip\noindent\begin{minipage}{\linewidth}\captionsetup{type=figure}\centering}{\end{minipage}\par\medskip}
\newenvironment{evidencetable}{\par\medskip\noindent\begin{minipage}{\linewidth}\captionsetup{type=table}\centering}{\end{minipage}\par\medskip}

\begin{document}
\SaveCVPRTitleCommands
\bookmark[page=1,level=0]{Main Paper}
\maketitle
\begin{abstract}
Occupancy-based world models connect three-dimensional scene understanding with future prediction and planning for autonomous driving. Current methods have two limitations: limited perception quality leaves scene initialization incomplete, while the lack of explicit local rigidity constraints permits structural drift during prediction. We propose EvoGauss a multimodal structured Gaussian evolution world model that addresses scene initialization and predictive consistency within a unified framework. EvoGauss reuses semantic Gaussians and encoder features from camera--LiDAR perception, then recurrently evolves scene geometry and semantics together with ego-trajectory prediction. We further design a local consistency training objective that penalizes relative-distance changes within reliable source neighborhoods while allowing common translation and rotation. On Occ3D-nuScenes, EvoGauss achieves state-of-the-art performance among the compared sensor-input world models, with 33.54\% mean mIoU and 57.38\% mean IoU over 1/2/3\,s under camera-mask evaluation at 9.21 FPS on a single RTX 4090.
\end{abstract}
\section{Introduction}
\label{sec:intro}

Occupancy-based world models forecast how three-dimensional scene geometry and semantics evolve, connecting autonomous driving perception with future trajectory decisions~\cite{occworld}.
These predictions place traffic participants, background structures, and ego motion in a common spatial framework for anticipating interactions and planning trajectories~\cite{gaussianad,gem}.

Progress in occupancy-based world modeling has centered on learning scene evolution from compact spatial representations.
Discrete occupancy tokens support joint scene and ego-motion prediction~\cite{occworld}, while dynamic queries reduce spatial redundancy and enable efficient regression-based forecasting~\cite{sparseworld}.
Gaussian-based approaches make spatial support explicit and extend world modeling to multimodal observations or continuous future prediction~\cite{gwm,gaussianad,gem}.
Despite these advances, forecasting remains constrained by limited perception quality at initialization and insufficient explicit local rigidity constraints during scene evolution.

\begin{figure}[t]
    \centering
    \includegraphics[width=\linewidth]{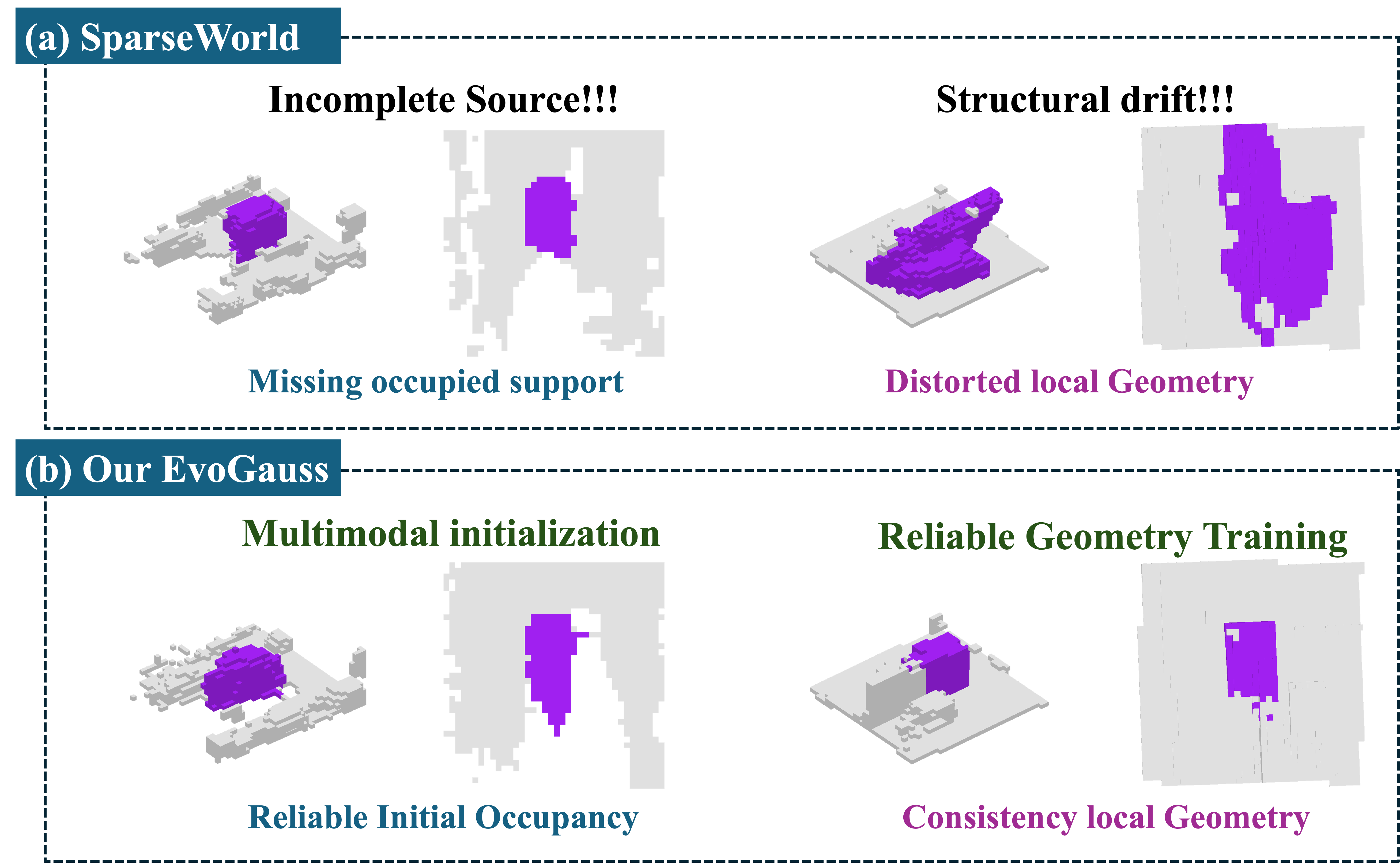}
    \caption{\method addresses incomplete initialization and structural drift. (a) SparseWorld shows missing occupied support at initialization (left) and distorted geometry during prediction (right). (b) Camera--LiDAR perception initializes \method's semantic Gaussians, while local consistency training regularizes distances within reliable neighborhoods. Perspective and top-down views highlight cars in blue and trucks in purple; gray voxels provide context.}
    \label{fig:graphic_abstract}
\end{figure}

These limitations hinder occupancy forecasting through two distinct mechanisms.
As shown in Fig.~\ref{fig:graphic_abstract}, inaccurate scene initialization typically requires the predictor to devote additional resources to scene completion.
Meanwhile, without explicit local consistency constraints during training, even regions accurately perceived at the current timestep can undergo structural drift in future predictions.
These observations highlight the importance of both reliable current-state perception and local motion consistency constraints for occupancy-based world models.

We propose \method, a multimodal structured Gaussian evolution world model for joint occupancy forecasting and planning.
Camera--LiDAR perception provides the initial semantic Gaussians and encoder features, so future prediction builds on the recovered scene geometry and semantics.
Unlike SparseWorld, which forecasts dynamic scene queries~\cite{sparseworld}, our proposed \method directly evolves the semantic Gaussian representation inherited from perception.
The predictor recurrently updates Gaussian positions and semantics, while interaction with the ego state couples scene evolution with trajectory prediction.
To preserve local structure during this evolution, we adapt local isometry~\cite{dynamicgaussians} into a consistency training objective over reliable source neighborhoods.
This objective penalizes changes in pairwise Gaussian distances within neighborhoods selected by semantic reliability and instance boundaries, while allowing common translation and rotation.
On Occ3D-nuScenes, \method achieves state-of-the-art forecasting among the compared sensor-input world models under camera-mask evaluation.
It attains 33.54\% mean mIoU and 57.38\% mean IoU over 1/2/3\,s, exceeding SparseWorld-TC-Large$^*$~\cite{sparseworldtc} by 3.65 and 3.86 percentage points, respectively.
\method runs at 9.21 FPS on a single RTX 4090.

Our contributions are threefold:
\begin{itemize}[leftmargin=*,itemsep=2pt,topsep=2pt]
\item We identify incomplete scene initialization and structural drift through a systematic diagnosis of occupancy forecasting. These findings motivate jointly improving current-state perception and preserving local geometry during future prediction.
\item We propose \method, a multimodal structured Gaussian evolution world model for joint occupancy forecasting and planning. The framework inherits semantic Gaussians and encoder features from camera--LiDAR perception to initialize future prediction with a more accurate current-state representation.
\item We introduce a local consistency training objective over source Gaussian neighborhoods selected by semantic reliability and instance boundaries. It discourages local deformation by penalizing changes in pairwise distances while allowing common translation and rotation.
\end{itemize}
\section{Related Work}
\label{sec:related}

\paragraph{3D Occupancy Perception.}
Camera-based occupancy perception uses monocular completion~\cite{monoscene}, voxel queries~\cite{voxformer}, tri-perspective features~\cite{tpvformer}, and dual-path volumetric processing~\cite{occformer}.
SurroundOcc addresses multi-camera occupancy~\cite{surroundocc}, while OpenOccupancy benchmarks sensor modalities~\cite{openoccupancy}.
BEVFormer learns spatiotemporal BEV features~\cite{bevformer}, and BEVFusion combines camera--LiDAR features~\cite{bevfusion}.
GaussianFormer and GaussianFormer-2 predict sparse semantic occupancy~\cite{gaussianformer,gaussianformer2}, GaussianOcc uses self-supervision~\cite{gaussianocc}, and SAGFormer studies adaptive semantic Gaussian allocation~\cite{sagformer}.
GaussianWorld and S2GO incorporate new observations for streaming perception~\cite{gaussianworld,s2go}.
\method inherits semantic Gaussians and encoder features from camera--LiDAR perception for future prediction.

\paragraph{Occupancy-based World Models.}
OccWorld uses joint scene--ego tokens~\cite{occworld}, while diffusion~\cite{occsora,dome} and temporal tokenization~\cite{occtens} offer other forecasting formulations.
SparseWorld regresses dynamic scene queries~\cite{sparseworld}, extended with trajectory conditioning in SparseWorld-TC~\cite{sparseworldtc}.
Cam4DOcc benchmarks camera-only forecasting~\cite{cam4docc}, OccProphet targets efficiency~\cite{occprophet}, and DriveWorld pretrains spatiotemporal representations~\cite{driveworld}.
COME adds scene-centric control~\cite{come}, while DFIT-OccWorld decouples static transformations and dynamic flow~\cite{dfit}.
OccStress examines perception errors and state corruptions~\cite{occstress}.
Gaussian-based methods use Gaussian priors for voxel forecasting~\cite{gwm} or connect Gaussians to prediction and planning~\cite{gaussianad,dlwm}.
GEM queries continuous future 4D Gaussians non-autoregressively~\cite{gem}.
\method recurrently evolves source 3D semantic Gaussians and inherited encoder features, jointly forecasting occupancy and ego trajectories without future observations.

\paragraph{Geometric Consistency in Dynamic Scenes.}
3D Gaussian Splatting supports radiance-field rendering~\cite{gsplat}, with dynamic extensions for deformation and 4D reconstruction~\cite{deformgs,4dgs}.
As-rigid-as-possible modeling preserves local rigidity~\cite{arap}, while Dynamic 3D Gaussians uses local rigidity and long-term local isometry for reconstruction and tracking~\cite{dynamicgaussians}.
We adapt neighborhood distance preservation to occupancy forecasting from an initial semantic Gaussian scene, selecting edges by semantic reliability and instance boundaries and aggregating penalties with class balancing.
Pairwise-distance penalties discourage local stretching and compression while allowing common translation and rotation.
\section{Diagnosing Occupancy Forecasting}
\label{sec:problem}

\begin{figure*}[t]
    \centering
    \includegraphics[width=\textwidth]{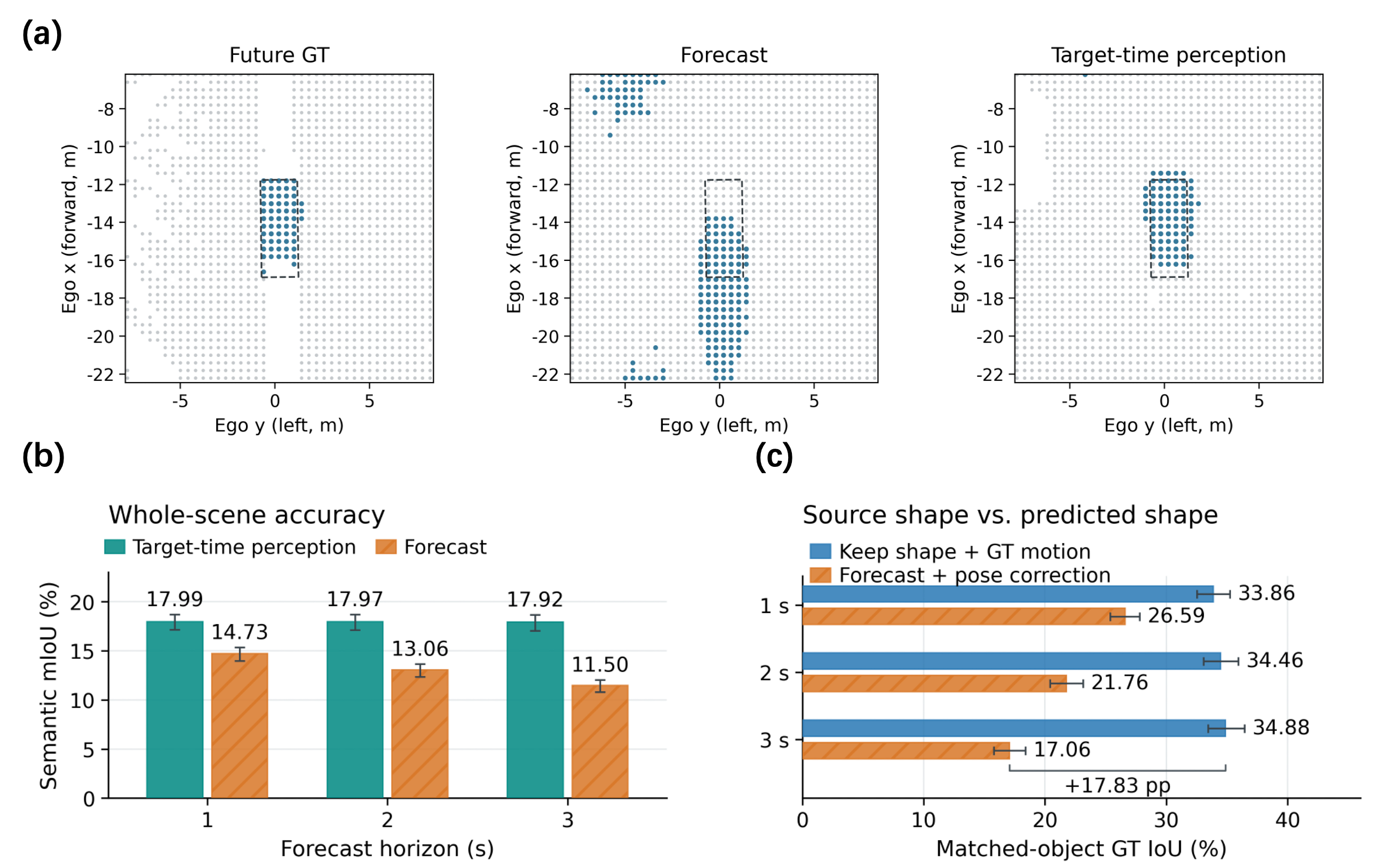}
    \caption{Diagnostics reveal perception errors and structural drift in SparseWorld. (a) A matched example compares future GT, forecasting, and target-time perception. (b) Full-validation semantic mIoU for target-time perception and forecasting. (c) Future-GT IoU of the shape-preserving reference and aligned forecast on GT-comparable fast-object subsets. Evaluation uses no camera mask; the reference and alignment are GT-assisted diagnostics.}
    \label{fig:diagnosis}
\end{figure*}

We diagnose perception quality and structural drift using the fixed official SparseWorld weights~\cite{sparseworld} (Fig.~\ref{fig:diagnosis}).
Forecasts use observations available at the source time, while target-time perception uses an observation window ending at the future target.
Both paths are evaluated against the same future occupancy labels without a visibility mask, covering all eligible origins in 150 validation scenes at 1/2/3\,s.

\subsection{Limited perception quality}
Target-time perception remains incomplete even when the model observes the target scene.
At 3\,s, its full-space semantic mIoU is 17.92\%, compared with 11.50\% for forecasting (Fig.~\ref{fig:diagnosis}b).
Perception remains near 18\% across horizons, while forecasts deteriorate.
This comparison motivates improving the initial scene representation and preserving its reliable content during prediction.

\subsection{Structural drift during forecasting}
Internal structural drift grows with the prediction horizon.
We track raw decoded point sets from source queries associated with fast GT objects (speed at least 2\,m/s).
Their pair-distance distributions are invariant to common translation, rotation, and point ordering.
Changes in these distributions quantify structural change in the associated representation, increasing from 0.822\,m at 1\,s to 2.600\,m at 3\,s.

A shape-preserving reference better matches future occupancy than the aligned forecast.
Current predicted point sets are transported by GT instance motion to form a shape-preserving reference.
Actual future point sets are rigidly aligned to this reference, adjusting their common pose while retaining the forecast's internal geometry.
This comparison tests whether the evolved shape matches future occupancy as well as the preserved source shape after reducing pose mismatch.
Both are evaluated against future GT on a GT-comparable fast-object subset.
At 3\,s, the reference achieves 34.88\% GT IoU, compared with 17.06\% for the aligned forecast (Fig.~\ref{fig:diagnosis}c).
The paired advantage is 17.83 percentage points, with a 95\% interval of [16.36, 19.50].
The broader geometry study also identifies substantial pose error; the shape comparison retains source-template errors and finite-alignment effects.
Query associations, subset supports, per-horizon sample counts, geometric controls, and complementary Gaussian-model analyses are detailed in the supplementary material.
These observations motivate multimodal scene initialization and a local consistency objective that preserves reliable geometry while permitting common translation and rotation.
\section{EvoGauss World Model}
\label{sec:method}

\begin{figure*}[t]
    \centering
    \includegraphics[width=\textwidth]{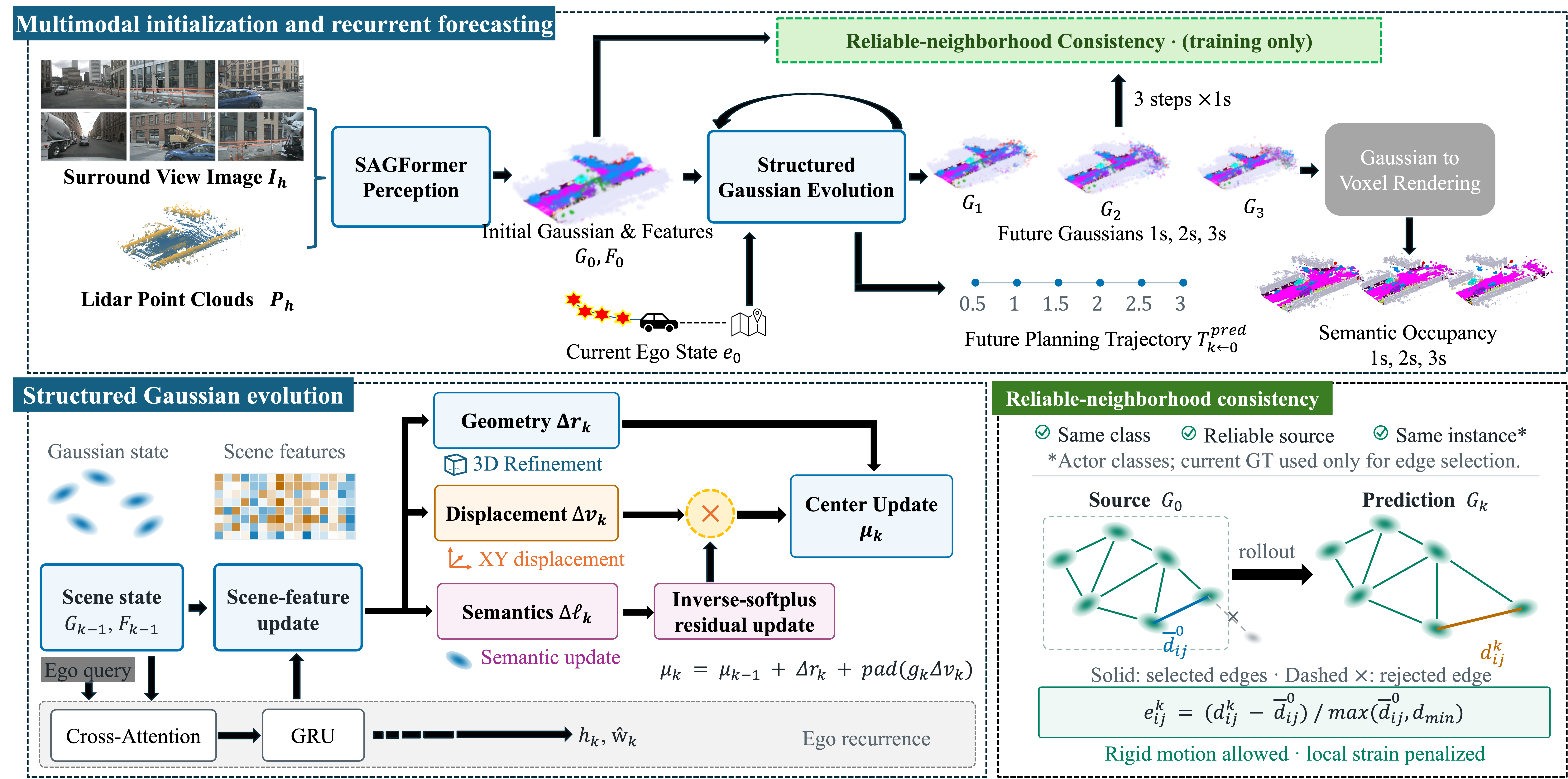}
    \caption{\textbf{Overview of \method.} \textbf{Top:} Camera--LiDAR perception initializes semantic Gaussians and features, which evolve jointly with the ego state to predict occupancy and waypoints. \textbf{Bottom left:} Geometric refinement, category-gated displacement, and semantic residuals update the scene through shared features and scene--ego interaction. \textbf{Bottom right:} During training, reliable source neighborhoods define reference edges whose relative-length changes are penalized, permitting common translation and rotation. The displayed 1/2/3\,s forecasts are selected from six recurrent steps at 0.5\,s intervals.}
    \label{fig:framework}
\end{figure*}

\method initializes a multimodal Gaussian scene and recurrently predicts semantic occupancy and ego waypoints, with a training-only local consistency objective (Fig.~\ref{fig:framework}).

\subsection{Multimodal Gaussian initialization}
SAGFormer~\cite{sagformer} camera--LiDAR perception supplies the initial semantic Gaussians from current surround-view images $I_0$ and accumulated scans $L_{-9:0}$:
\begin{equation}
G_0=\{(\boldsymbol\mu_i^0,\Sigma_i^0,\alpha_i^0,
\boldsymbol s_i^0)\}_{i=1}^{N},
\label{eq:initial-state}
\end{equation}
where $\boldsymbol\mu_i^0\in\mathbb R^3$, $\Sigma_i^0$, and $\alpha_i^0$ are centers, covariances, and opacities, and $\boldsymbol s_i^0\in\mathbb R_{+}^{17}$ are positive semantic contributions.
The corresponding encoder features $F_0=\{\boldsymbol f_i^0\}_{i=1}^{N}$ are exported for forecasting.
Conditioned on $(G_0,F_0)$ and current ego state $e_0$, the model predicts six states and waypoints at $t_k=0.5k$\,s in the fixed source ego frame.
Centers, semantic contributions, and features evolve; Gaussian count, covariances, and opacities remain fixed.
Future sensor observations are unavailable to the predictor.

\subsection{Structured Gaussian evolution}
We apply SparseWorld's residual forecasting decomposition~\cite{sparseworld} to native semantic Gaussians, coupling geometric, displacement, and semantic updates through shared features:
\begin{equation}
(G_k,F_k,h_k,\hat{\boldsymbol w}_k)
=\mathcal D_\theta(G_{k-1},F_{k-1},h_{k-1},e_0),
\label{eq:rollout}
\end{equation}
where $h_k$ is the recurrent ego state and $\hat{\boldsymbol w}_k\in\mathbb R^2$ the predicted waypoint.
An ego query reads Gaussian features through cross-attention; a GRU updates the ego state for waypoint prediction.
Hidden states and waypoints feed back into scene-feature updates and subsequent position encoding.

\paragraph{Semantic evolution.}
The semantic branch updates positive contributions in inverse-softplus space:
\begin{equation}
\boldsymbol s_i^k=\softplus\!\left(
\softplus^{-1}(\boldsymbol s_i^{k-1})+\Delta\boldsymbol\ell_i^k\right).
\label{eq:semantic}
\end{equation}
This changes both the class distribution and total semantic contribution, affecting semantic labels and occupied support.

\paragraph{Geometric evolution.}
Per-Gaussian geometric refinement supplies a three-dimensional correction; displacement supplies an additional planar update for movable categories:
\begin{align}
\Delta\boldsymbol r_i^k&=b_r\tanh(\boldsymbol r_i^k),\\
\Delta\boldsymbol v_i^k&=b_v\tanh(\boldsymbol v_i^k),
\end{align}
where $\boldsymbol r_i^k\in\mathbb R^3$, $\boldsymbol v_i^k\in\mathbb R^2$, and $b_r,b_v$ bound each coordinate in meters per step.
The updated semantics define $g_i^k=\mathbf 1[\arg\max_c s_{ic}^k\in\mathcal C_{\mathrm{mov}}]$, giving
\begin{equation}
\boldsymbol\mu_i^k=\boldsymbol\mu_i^{k-1}
+\Delta\boldsymbol r_i^k
+\pad_{xy\rightarrow xyz}(g_i^k\Delta\boldsymbol v_i^k).
\label{eq:center}
\end{equation}
$\mathcal C_{\mathrm{mov}}$ comprises Occ3D classes 2--10, including traffic cones, so the gate expresses semantic movability rather than observed motion.
Residual output layers are zero-initialized.

\paragraph{Occupancy readout.}
The inherited Gaussian readout maps each predicted scene to target-grid occupancy:
\begin{equation}
\hat O_k=\mathcal R(G_k;T_{k\leftarrow0}).
\label{eq:readout}
\end{equation}
Recorded GT ego poses supply $T_{k\leftarrow0}$ for output-coordinate alignment of centers, covariances, and spatial support; they do not condition the decoder or planner.

\subsection{Reliable-neighborhood local consistency}
Independent residuals can distort neighboring centers, while penalizing displacement would discourage valid object motion.
We adapt local isometry~\cite{dynamicgaussians} to constrain relative geometry after both spatial updates in Eq.~\eqref{eq:center}.

\paragraph{Reliable source neighborhoods.}
For each source class $c$, a fixed edge set $E_c$ connects nearby Gaussians with matching classes, center labels agreeing with current GT occupancy, and normalized maximum semantic contributions meeting a confidence threshold.
Actor endpoints must additionally share an unambiguous, same-class current GT box; static classes, barriers, and traffic cones use local same-class edges.
Boxes are used only in the training loss.
Reference lengths $\bar d_{ij}^0=\sg(\|\boldsymbol\mu_i^0-\boldsymbol\mu_j^0\|_2)$ and reliability/distance weights $w_{ij}$ are stopped-gradient quantities, fixed with the edges throughout each rollout.

\paragraph{Relative-distance objective.}
For each selected edge, normalized strain is
\begin{equation}
e_{ij}^k=\frac{\|\boldsymbol\mu_i^k-\boldsymbol\mu_j^k\|_2-\bar d_{ij}^0}
{\max(\bar d_{ij}^0,d_{\min})},
\end{equation}
where $d_{\min}>0$ limits amplification by short edges.
We apply a Huber penalty $\rho_\delta$, normalize within each class, then balance classes and average forecast steps:
\begin{align}
\mathcal L_c^k&=
\frac{\sum_{(i,j)\in E_c}w_{ij}\rho_\delta(e_{ij}^k)}
{\sum_{(i,j)\in E_c}w_{ij}+\epsilon},\nonumber\\
\mathcal L_{\mathrm{local}}&=
\frac{1}{K}\sum_{k=1}^{K}
\frac{\sum_{c\in\mathcal C_a}\beta_c\mathcal L_c^k}
{\sum_{c\in\mathcal C_a}\beta_c}.
\label{eq:local}
\end{align}
Here $K=6$ and $\mathcal C_a$ contains classes with nonzero edge support and positive $\beta_c$; samples without active edges contribute zero.
Class normalization prevents edge-rich classes from dominating.
Common translation and rotation preserve pairwise distances, whereas stretching and compression incur a penalty.
Occupancy supervision continues to determine placement and semantic contributions.

\subsection{Training and inference}
Current/future occupancy supervision, ego-waypoint supervision, and geometric-residual regularization form $\mathcal L_{\mathrm{base}}$:
\begin{equation}
\mathcal L=\mathcal L_{\mathrm{base}}
+\lambda_{\mathrm{local}}\mathcal L_{\mathrm{local}}.
\label{eq:total-loss}
\end{equation}
Joint training retains current-occupancy supervision, while stopped source references anchor the local objective without freezing perception.
Inference encodes observations once and recurrently forecasts states and waypoints; neighborhood construction and box supervision are training-only operations.
Architecture settings, neighborhood parameters, and training details appear in the supplementary material.
\section{Experiments}
\label{sec:experiments}

We evaluate occupancy forecasting, open-loop planning, qualitative evolution, branch interactions, and local consistency.

\begin{table*}[t]
\caption{Sensor-input 4D occupancy forecasting on Occ3D-nuScenes. Avg. uses 1/2/3\,s. CM: camera mask (Y/N: on/off; NR: unverified). The complete comparison is in the supplementary material.}
\label{tab:benchmark}
\centering\small
\setlength{\tabcolsep}{2.5pt}
\begin{tabular}{@{}llcrrrrrrrrr@{}}
\toprule
\multirow{2}{*}{Method} & \multirow{2}{*}{Input} & \multirow{2}{*}{CM} & \multicolumn{4}{c}{Semantic mIoU (\%) $\uparrow$} & \multicolumn{4}{c}{Geometric IoU (\%) $\uparrow$} & \multirow{2}{*}{FPS $\uparrow$} \\
\cmidrule(lr){4-7}\cmidrule(lr){8-11}
& & & 1s & 2s & 3s & Avg. & 1s & 2s & 3s & Avg. & \\
\midrule
SparseWorld~\cite{sparseworld} & Camera & NR & 14.93 & 13.15 & 11.51 & 13.20 & 22.96 & 22.10 & 21.05 & 22.03 & 8.00 \\
$I^{2}$-World-STC~\cite{i2world} & Camera & NR & 21.67 & 18.78 & 16.47 & 18.97 & 30.55 & 28.76 & 26.99 & 28.77 & 4.21 \\
DOME-F~\cite{dome} & Camera & NR & 24.12 & 17.41 & 13.24 & 18.25 & 35.18 & 27.90 & 23.44 & 28.84 & -- \\
DTT~\cite{dtt} & Camera & NR & 24.87 & 18.30 & 15.63 & 19.60 & 38.98 & 37.45 & 31.89 & 36.11 & -- \\
COME~\cite{come} & Camera & NR & 26.56 & 21.73 & 18.49 & 22.26 & 48.08 & 43.84 & 40.28 & 44.07 & -- \\
SparseWorld-TC-Large$^*$~\cite{sparseworldtc} & Camera & Y & 32.76 & 29.62 & 27.28 & 29.89 & 55.28 & 53.56 & 51.71 & 53.52 & 2.08 \\
GEM~\cite{gem} & Camera & NR & 15.71 & 13.62 & 11.46 & 13.60 & 25.56 & 24.03 & 21.86 & 23.82 & -- \\
GEM (LiDAR init.)~\cite{gem} & Camera+LiDAR & NR & 18.66 & 15.93 & 13.02 & 15.87 & 31.56 & 28.94 & 25.42 & 28.64 & -- \\
\midrule
\method & Camera+LiDAR & N & 28.45 & 25.27 & 22.74 & 25.49 & 46.49 & 43.04 & 39.72 & 43.08 & \multirow{2}{*}{9.21} \\
\textbf{\method} & Camera+LiDAR & Y & \textbf{37.91} & \textbf{33.25} & \textbf{29.47} & \textbf{33.54} & \textbf{62.72} & \textbf{57.30} & \textbf{52.11} & \textbf{57.38} &  \\
\bottomrule
\end{tabular}
\par\smallskip
{\footnotesize $*$: DINOv3-Base.}
\end{table*}

\begin{table*}[t]
\caption{Open-loop motion planning on Occ3D-nuScenes. Aux. Sup.: auxiliary supervision; $\dagger$: ego-state input. Our L2 is mean-waypoint error; Avg. uses 1/2/3\,s.}
\label{tab:planning}
\centering\footnotesize
\setlength{\tabcolsep}{4pt}
\begin{tabular}{@{}llrrrrrrrr@{}}
\toprule
\multirow{2}{*}{Method} & \multirow{2}{*}{Aux. Sup.} & \multicolumn{4}{c}{L2 (m) $\downarrow$} & \multicolumn{4}{c}{Collision Rate (\%) $\downarrow$} \\
\cmidrule(lr){3-6}\cmidrule(lr){7-10}
& & 1s & 2s & 3s & Avg. & 1s & 2s & 3s & Avg. \\
\midrule
UniAD~\cite{uniad} & \shortstack[l]{Map, Box, Motion,\\Track, Occ} & 0.48 & 0.96 & 1.65 & 1.03 & 0.05 & 0.17 & 0.71 & 0.31 \\
OccNet~\cite{occnet} & Map, Box, 3D Occ & 1.29 & 2.13 & 2.99 & 2.14 & 0.21 & 0.59 & 1.37 & 0.72 \\
OccWorld-D~\cite{occworld} & 3D Occ & 0.52 & 1.27 & 2.41 & 1.40 & 0.12 & 0.40 & 2.08 & 0.87 \\
OccLLaMA-F$^{\dagger}$~\cite{occllama} & 3D Occ & 0.38 & 1.07 & 2.15 & 1.20 & 0.06 & 0.39 & 1.65 & 0.70 \\
PreWorld~\cite{preworld} & 2D, 3D Occ & 0.41 & 1.16 & 2.32 & 1.30 & 0.50 & 0.88 & 2.42 & 1.27 \\
PreWorld$^{\dagger}$~\cite{preworld} & 2D, 3D Occ & 0.22 & 0.30 & 0.40 & 0.31 & 0.21 & 0.66 & 0.71 & 0.53 \\
SparseWorld~\cite{sparseworld} & 3D Occ & 0.49 & 0.94 & 1.47 & 0.97 & 0.18 & 0.78 & 1.88 & 0.95 \\
SparseWorld$^{\dagger}$~\cite{sparseworld} & 3D Occ & 0.19 & 0.25 & 0.36 & 0.27 & 0.11 & 0.29 & 0.46 & 0.29 \\
GEM$^{\dagger}$~\cite{gem} & 3D Occ & 0.19 & 0.26 & 0.35 & 0.27 & 0.09 & 0.14 & 0.26 & 0.16 \\
\midrule
\textbf{\method}$^{\dagger}$ & 3D Occ & 0.17 & 0.20 & 0.24 & 0.21 & 0.06 & 0.13 & 0.24 & 0.14 \\
\bottomrule
\end{tabular}
\par\smallskip
\begin{minipage}{\textwidth}\footnotesize
\method uses camera+LiDAR and 3D occupancy auxiliary supervision, with the same checkpoint as Table~\ref{tab:benchmark}.
\end{minipage}
\end{table*}

\subsection{Setup and evaluation}
\paragraph{Dataset and inputs.}
Occ3D-nuScenes~\cite{occ3d,nuscenes} provides 700 training and 150 validation scenes.
The $200\times200\times16$ grid at 0.4\,m resolution covers $[-40,40]\times[-40,40]\times[-1,5.4]$\,m; semantic mIoU averages the 17 occupied classes, excluding free space (class 17).
Images are resized by 0.44 and cropped to $704\times256$; perception uses the current and nine historical LiDAR scans.

\paragraph{Evaluation protocols.}
The sensor-input comparison retains each baseline's published inputs and evaluation conditions.
Tables~\ref{tab:benchmark} and~\ref{tab:planning} use the same four-GPU epoch-19 \method checkpoint.
Camera-masked evaluation uses the official mask and a validation count matching SparseWorld; the unmasked benchmark and matched continuation use all 4,219 eligible origins.
Ablations follow Sec.~\ref{sec:ablations}.
The supplement provides the full comparison, including GT-occupancy-input references, checkpoint details, baseline trajectory conditions, and score provenance.

\paragraph{Metrics.}
Benchmark semantic mIoU and geometric IoU (\%) average 1/2/3\,s; local consistency uses the prespecified mean over six half-second future horizons.
Both exclude the current frame in the logger's 0/1/2/3\,s average.
Planning $\mathrm{L2}_{\mathrm{mean}}(t)$ averages Euclidean waypoint errors from 0.5\,s through $t$; Avg. averages its 1/2/3\,s values.
Unless stated otherwise, occupancy intervals use 2,000 paired scene-bootstrap samples with pooled confusion matrices.
Class-wise intervals are exploratory and unadjusted for multiple comparisons.

\subsection{Occupancy forecasting}
\method leads the compared sensor-input world models under camera-mask evaluation on Occ3D-nuScenes (Table~\ref{tab:benchmark}).
Its 33.54\% mean mIoU and 57.38\% mean geometric IoU exceed SparseWorld-TC-Large$^*$ by 3.65 and 3.86 points, respectively.
At 3\,s, scores remain 29.47\% and 52.11\%.

Without masking, mean mIoU and geometric IoU are 25.49\% and 43.08\%.
Table~\ref{tab:benchmark} retains camera-only and LiDAR-initialized GEM~\cite{gem}; masked scores for \method and SparseWorld-TC apply camera masking to both semantic and geometric evaluation~\cite{sparseworldtccode}.
Per-class and current-perception scores appear in the supplement.

\subsection{Open-loop planning}
\method achieves 0.205628\,m average mean-waypoint error and 0.244120\,m at 3\,s (Table~\ref{tab:planning}).
Collision rates at 1/2/3\,s are 0.06\%, 0.13\%, and 0.24\%, averaging 0.14\%.
The table retains evaluated SparseWorld configurations~\cite{sparseworld} and published GEM results~\cite{gem}; our scores average half-second waypoint errors over each trajectory prefix.
Table~\ref{tab:local} gives the paired local-consistency comparison.

\begin{figure*}[t]
\centering
\includegraphics[width=\textwidth]{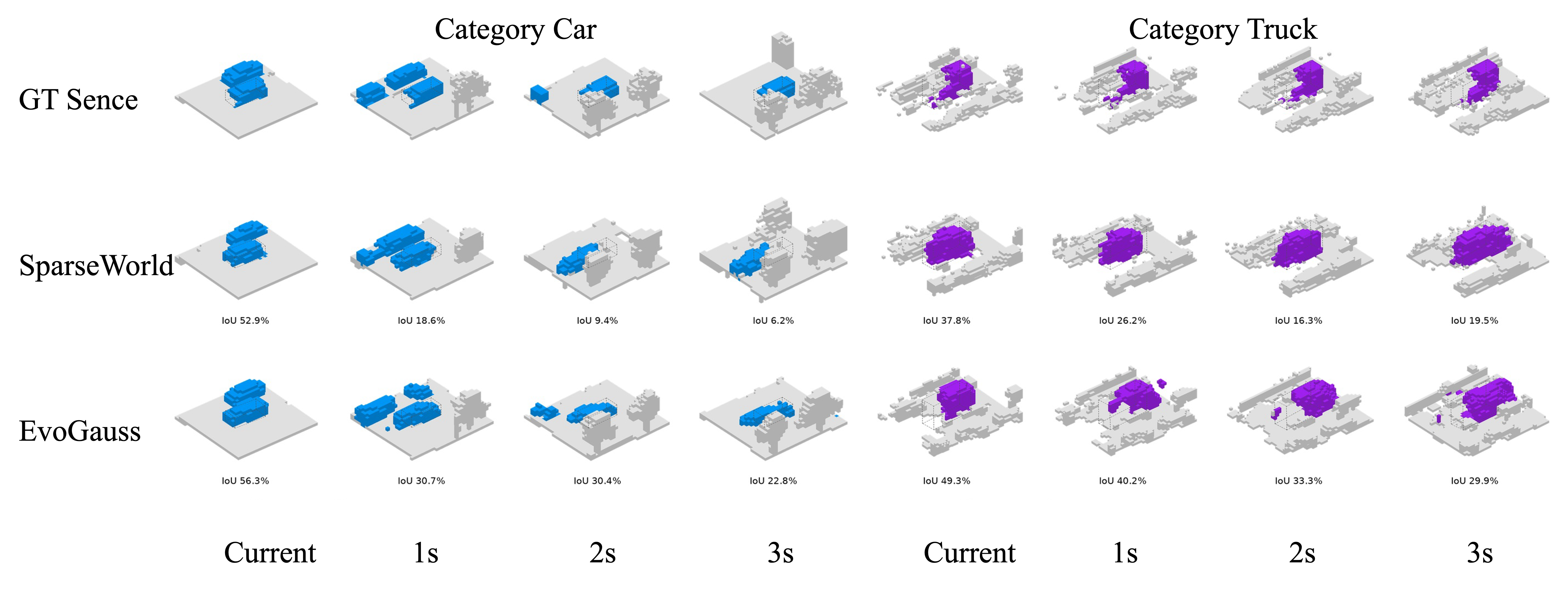}
\caption{Dynamic-object occupancy forecasts. Cars (left) and trucks (right) are shown at the current frame and 1/2/3\,s. Rows compare GT, SparseWorld, and \method. Target-class voxels are colored blue or purple; gray voxels provide scene context. The displayed IoUs refer to these examples.}
\label{fig:dynamic-qual}
\end{figure*}

\begin{figure*}[t]
\centering
\includegraphics[width=0.95\textwidth]{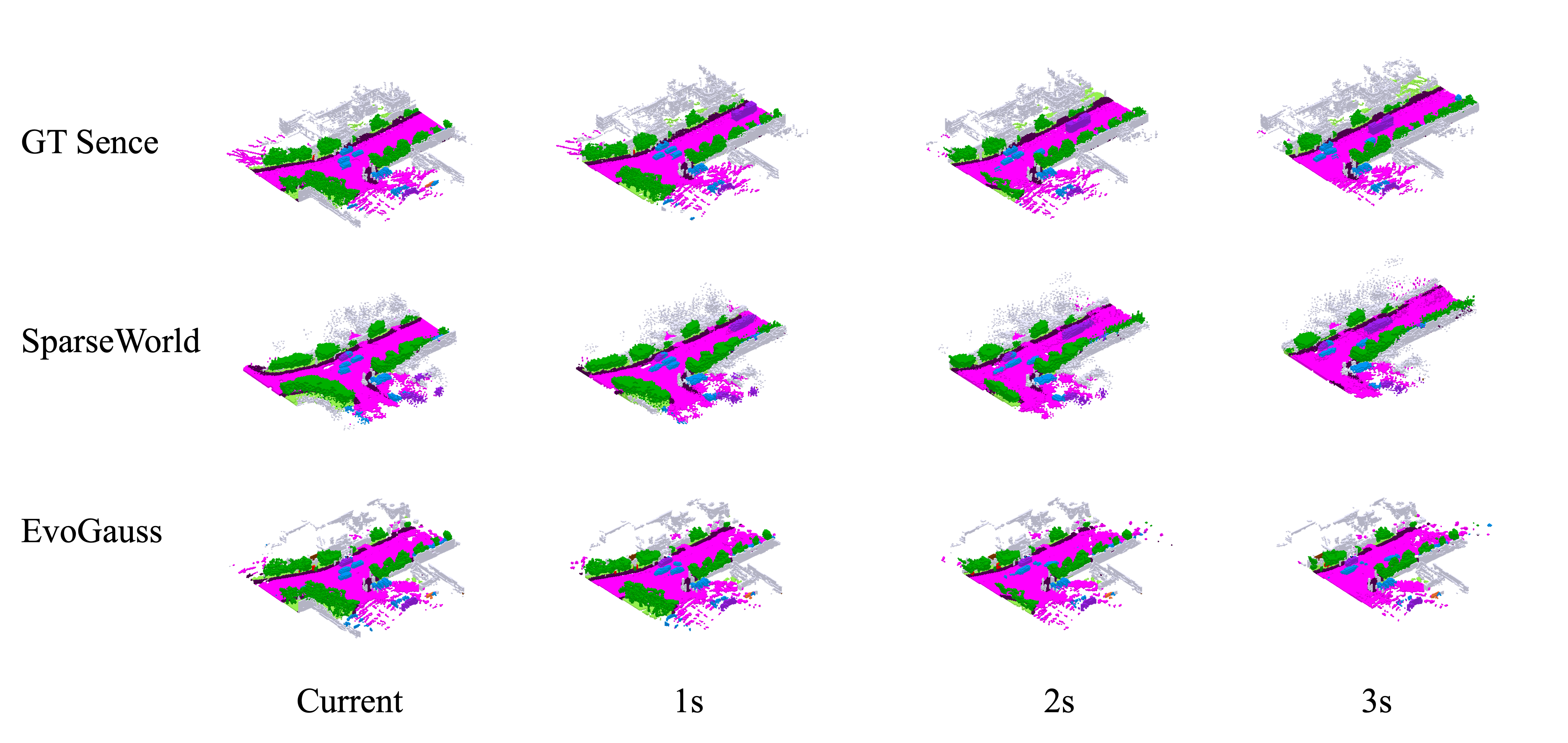}
\caption{Full-scene semantic occupancy forecasting. Rows show GT, SparseWorld, and \method; columns show the current frame and 1/2/3\,s. Semantic colors are consistent across the compared rows.}
\label{fig:scene-qual}
\end{figure*}

\subsection{Qualitative results}
Figures~\ref{fig:dynamic-qual} and~\ref{fig:scene-qual} compare occupancy from the current frame to 3\,s.
In the dynamic crops, \method retains more of the car and truck bodies, with displayed 3\,s IoUs of 22.8\% and 29.9\%, respectively, versus 6.2\% and 19.5\% for SparseWorld.
The full-scene views complement these crops by showing road surfaces, vegetation, and traffic participants within a consistent semantic layout.
Additional scenes are provided in the supplementary material.

\begin{table}[tbp]
\caption{Eight core branch combinations on the fixed epoch-4 checkpoint, without camera masking. Checkmarks retain branch updates during inference; all variants share the trained weights and 150 source states.}
\label{tab:branches}
\centering\small
\renewcommand{\arraystretch}{1.2}
\setlength{\tabcolsep}{3pt}
\begin{tabular}{@{}cccrrr@{}}
\toprule
\multirow{2}{*}{reg} & \multirow{2}{*}{vel} & \multirow{2}{*}{cls} & \multicolumn{3}{c}{mIoU (\%) $\uparrow$} \\
\cmidrule(lr){4-6}
& & & 1s & 2s & 3s \\
\midrule
-- & -- & -- & 27.38 & 24.27 & 21.72 \\
$\checkmark$ & -- & -- & 27.65 & 24.46 & 21.84 \\
-- & $\checkmark$ & -- & 28.34 & 24.95 & 22.17 \\
$\checkmark$ & $\checkmark$ & -- & 28.51 & 25.12 & 22.27 \\
-- & -- & $\checkmark$ & 26.70 & 23.37 & 20.78 \\
$\checkmark$ & -- & $\checkmark$ & 27.18 & 23.94 & 21.30 \\
-- & $\checkmark$ & $\checkmark$ & 28.49 & 25.00 & 22.21 \\
$\checkmark$ & $\checkmark$ & $\checkmark$ & \textbf{28.94} & \textbf{25.63} & \textbf{22.92} \\
\bottomrule
\end{tabular}
\end{table}

\subsection{Ablation Studies}
\label{sec:ablations}
\subsubsection{Evolution branches and their interactions}
We evaluate 14 branch interventions on the fixed epoch-4 checkpoint without camera masking, using 150 origins (one per validation scene).
All variants share perceived Gaussians and features; branch updates are zeroed from the first step while hidden states and planning are recomputed.
\texttt{none} preserves source geometry and semantics with the same future-grid readout.

Table~\ref{tab:branches} shows eight core combinations. At 3\,s, removing reg, vel, or cls from the full model reduces mIoU by 0.71, 1.62, or 0.65 points, respectively.
Full-model mIoU is 22.92\%, versus 21.72\% for persistence; cls alone falls 0.95 points below persistence but benefits the complete geometry model.
The vel--cls interaction is +1.09 points at 3\,s, averaged over reg states.
All interventions and context-averaged Shapley effects appear in the supplement.

\begin{table}[tbp]
\caption{Paired local consistency ablation on 4,219 origins without camera masking. Control omits the local objective. (a) Occupancy mIoU; $\Delta$ is in percentage points, and future avg. uses six horizons. (b) Mean-waypoint planning L2; Avg. uses 1/2/3\,s. Initial is the shared starting checkpoint.}
\label{tab:local}
\centering\small
\renewcommand{\arraystretch}{1.2}
\setlength{\tabcolsep}{3pt}
{\footnotesize\textbf{(a) Occupancy mIoU (\%) $\uparrow$}}\par\smallskip
\begin{tabular}{lrrr}
\toprule
Time & Control & \method & $\Delta$ \\
\midrule
0s & 33.86 & 34.31 & +0.449 \\
0.5s & 29.72 & 30.74 & +1.019 \\
1s & 27.80 & 28.58 & +0.782 \\
1.5s & 26.13 & 26.87 & +0.743 \\
2s & 24.98 & 25.39 & +0.414 \\
2.5s & 23.44 & 24.06 & +0.616 \\
3s & 22.31 & 22.82 & +0.509 \\
Future avg. & 25.7300 & 26.4105 & +0.6805 \\
\bottomrule
\end{tabular}
\par\medskip
{\footnotesize\textbf{(b) Planning L2 (m) $\downarrow$}}\par\smallskip
\begin{tabular}{lrrr}
\toprule
Horizon & Initial & Control & \method \\
\midrule
1s & 0.176664 & 0.169160 & 0.169261 \\
2s & 0.220944 & 0.203105 & 0.203503 \\
3s & 0.270496 & 0.243822 & 0.244120 \\
Avg. & 0.222701 & 0.205362 & 0.205628 \\
\bottomrule
\end{tabular}
\end{table}

\subsubsection{Local consistency objective}
We jointly fine-tune perception and prediction with or without local consistency on the same 19,730 training origins for 19,730 updates.
Both arms start from identical weights with fresh AdamW optimizers, identical sample order, and deterministic augmentations; unmasked evaluation uses all 4,219 eligible validation origins.
The loss weight is calibrated on three training samples using the reg/vel gradient ratio; the learning-rate schedule, loss warmup, and seed appear in the supplement.

Local consistency increases six-horizon mean mIoU from 25.7300\% to 26.4105\%, a 0.6805-point gain (Table~\ref{tab:local}).
The 1/2/3\,s means are 25.03\% and 25.60\% (+0.5682 points); all future point differences are positive, largest at 0.5\,s.
Current mIoU also differs by 0.4492 points, so joint fine-tuning affects perception and future evolution.
Mean planning L2 changes from 0.205362\,m to 0.205628\,m, an increase of 0.000266\,m (Table~\ref{tab:local}(b)).
The original class/region evaluation is reported separately in the supplement.

\subsection{Spatial coverage}
In the original class/region evaluation, regions entering the future grid from outside the source modeling volume remain a distinct source of missed occupancy.
At 3\,s, these regions contain approximately 19--22\% of the GT voxels in each of six static classes, yet their GT-to-free rates remain about 93--96\% in both continuation arms.
The paired intervals for changes in missed occupancy all include zero.
Distance preservation does not allocate support to new regions; supplementary tables separate these deficits from errors inside the original modeling volume.

\subsection{Efficiency}
\label{sec:pending}
\method runs at 9.21 FPS on a single RTX 4090.
The implementation contains approximately 30.089M perception parameters and 0.437M world-decoder parameters.
Peak inference memory is 4357\,MB.
\section{Discussion}
\label{sec:discussion}
Our local consistency objective produces clearer gains for dynamic object classes, particularly cars and trucks, while improvements for static categories remain limited.
Static-scene failures include degradation within the original modeling volume and erroneous predictions in regions entering the future grid from outside that volume.
Our method remains limited in both cases: preserving local center distances does not directly preserve rendered semantic occupancy, and evolving a fixed set of source Gaussians does not explicitly create support in newly entering regions.
\section{Conclusion}
We introduced \method, a multimodal structured Gaussian evolution world model for occupancy forecasting and planning.
Camera--LiDAR semantic Gaussians and encoder features initialize recurrent scene evolution and ego-trajectory prediction.
Local consistency training penalizes relative-distance changes within reliable source neighborhoods while allowing common translation and rotation.
On Occ3D-nuScenes, \method leads the compared sensor-input world models with 33.54\% mean mIoU and 57.38\% mean IoU over 1/2/3\,s under camera masking, at 9.21 FPS on a single RTX 4090.
Matched training improves six-horizon mean mIoU by 0.6805 percentage points with nearly unchanged mean planning error.

\section*{Acknowledgments}
\noindent\textbf{LLM Usage Statement.}
OpenAI Codex was used to implement code throughout this work, summarize experimental data, create plots for selected experiments, and assist with manuscript preparation, including checking and polishing.
The first author closely supervised the entire workflow and guided the research direction.
All text in the manuscript was rigorously reviewed by the authors.

\onecolumn
\raggedbottom
\bookmark[page=\value{page},level=0]{Supplementary Material}
\PrintSupplementTitle
\appendix
\setcounter{figure}{0}
\setcounter{table}{0}
\setcounter{equation}{0}
\renewcommand{\thefigure}{S\arabic{figure}}
\renewcommand{\thetable}{S\arabic{table}}
\renewcommand{\theHfigure}{supp.\arabic{figure}}
\renewcommand{\theHtable}{supp.\arabic{table}}
\renewcommand{\theHequation}{supp.\arabic{equation}}

\section{Experimental Identities and Reproduction}

This supplement collects the existing experimental figures and additional CSV-derived tables.
The camera-mask epoch-19 benchmark, epoch-4 diagnostic sample, and earlier epoch-4 paired continuation remain separate experiments.
The main occupancy and planning benchmarks in Tables 1 and 2 use the same \method checkpoint.
All reported results retain their original model and evaluation identity.
The local-rigidity ablation provides the full-space continuation comparison below.
The epoch-19 configuration is \path{img_voxel_react_occ3d_fast_v5_lidar10f_world_model}.

\begin{evidencetable}
\caption{Recorded architecture and local-objective settings. Parameters of the earlier continuation are not automatically assigned to the epoch-19 training run.}
\centering\footnotesize
\begin{tabular}{lr}
\toprule
Setting & Value\\
\midrule
Current camera views / resolution & 6 / $704\times256$\\
Current + historical LiDAR scans & 10\\
Exported Gaussian feature dimension & 128\\
Current ego-state dimension & 21\\
Forecast steps / interval & 6 / 0.5\,s\\
reg coordinate bound & 0.2\,m/step\\
vel coordinate bound & 10\,m/step\\
Same-class nearest neighbors & 8\\
Maximum edge radius & 1.6\,m\\
Distance weighting scale $\sigma$ & 0.8\,m\\
Normalization floor $d_{\min}$ & 0.4\,m\\
Huber threshold $\delta$ & 0.1\\
Maximum class-share threshold & 0.2\\
Local-loss weight, earlier experiment & 0.104701379\\
Local-loss warmup, earlier experiment & 500 steps\\
Training seed / batch size & 17 / 1\\
Gradient accumulation / clip norm & 1 / 5\\
Local-rigidity preflight peak memory & 11.53\,GiB\\
Inference GPU / reported throughput & RTX 4090 / 9.21 FPS\\
Peak inference memory & 4357\,MB\\
\bottomrule
\end{tabular}
\end{evidencetable}

The paired planning comparison is reported in main Table 4(b).
The saved planning summary contains per-waypoint errors at 0.5-second intervals over the same complete six-step trajectories.
The planning comparison uses 3D occupancy auxiliary supervision, with collision rates of 0.06\%/0.13\%/0.24\% at 1/2/3\,s and a 0.14\% average.
Prefix averaging gives $\mathrm{L2}_{\mathrm{mean}}$ directly; it commutes with averaging over the 4,219 validation origins.
The paired mean L2 changes from 0.205362\,m to 0.205628\,m, so these measurements do not establish a planning improvement from the local objective.
The completed full-space model obtains 28.5817/25.3939/22.8191 mIoU at 1/2/3\,s, averaging 25.5982; the revised aggregate Control averages 25.0300.
The six-horizon comparison is 26.4105 versus 25.7300, a 0.6805-point difference.
The aggregate Control update does not revise the saved planning outputs or the archived class/region statistics below.

The epoch-19 validation sample count matches SparseWorld according to the supplied project clarification.
The earlier paired experiment uses 700/150 training/validation scenes and 19,730/4,219 eligible origins.
Eligibility follows the existing adapter condition $\texttt{trajectory\_index}\geq5$ and $\texttt{trajectory\_index}+7<\texttt{scene\_length}$.
The original current-perception validation set contains 6,019 samples; current-perception results and future-window results therefore have distinct denominators.

The class-balanced local objective uses the Huber penalty
\begin{equation}
\rho_\delta(e)=
\begin{cases}\frac12 e^2,& |e|\leq\delta,\\
\delta(|e|-\frac12\delta),& |e|>\delta.
\end{cases}
\end{equation}
Source edge lengths and reliability/distance weights are stopped-gradient references.
For a common rigid transform, $\|R\boldsymbol\mu_i+t-(R\boldsymbol\mu_j+t)\|_2=\|\boldsymbol\mu_i-\boldsymbol\mu_j\|_2$, explaining the translation/rotation invariance of this center-distance objective.
Covariance is not updated by the objective.
For the local-neighborhood selection used here, static same-class edges can still cross physical object boundaries.

\paragraph{Method implementation details.}
The bounds in the main-text transition are $b_r=0.2$\,m and $b_v=10$\,m per coordinate per step.
The displacement branch is evaluated for all Gaussians before applying the hard category gate, which uses the updated semantic contributions.
It predicts displacement per 0.5-second step, rather than velocity in meters per second.
Source-perception densification precedes the rollout; the future predictor keeps the resulting Gaussian count, scales, rotations, and opacities fixed.

Local edge construction uses eight same-class nearest neighbors within 1.6\,m, with normalized maximum source semantic-contribution share at least 0.2 and current GT class agreement at each endpoint.
Same-instance filtering applies to cars, buses, trucks, construction vehicles, trailers, bicycles, motorcycles, and pedestrians.
The current GT boxes are removed before the predictor call, and no future boxes are used.
Class weights $\beta_c$ are 1 for cars, buses, trucks, construction vehicles, and trailers; 0.25 for pedestrians, bicycles, motorcycles, barriers, and traffic cones; 0.1 for static classes 11--16; and zero for others.
All six forecast horizons receive equal weight.
The local weight is calibrated from three training samples using the reg/vel gradient-norm ratio, and enabled linearly over the first 500 updates.

The local objective acts on centers after both spatial updates.
The stopped reliability/distance weight used in the local objective is
\begin{equation}
w_{ij}=\sg\!\left[a_i a_j G_{ij}
\exp\!\left(-\frac{(\bar d_{ij}^0)^2}{2\sigma^2}\right)\right],
\end{equation}
where $a_i\in[0,1]$ is source reliability, $G_{ij}$ is the instance-compatibility indicator, and $\sigma$ is the distance scale.
For classes using same-class edges only, $G_{ij}=1$.
The geometric objective has no direct differentiable path through the discrete semantic gate to the semantic branch, whose outputs remain supervised by the occupancy losses.
Sparse edge-distance constraints do not guarantee strict rigidity of an entire instance or rotation of its anisotropic Gaussian support.
The inherited occupancy readout includes a free-space background contribution; fixed opacity therefore permits changing rendered occupancy when Gaussian centers or semantic contributions evolve.
The framework supports both frozen-perception training and joint fine-tuning; the matched continuation uses the latter.

\paragraph{Matched continuation schedule.}
Both arms use independent fresh AdamW optimizers, identical sample order, deterministic augmentations, and 19,730 updates with training seed 17.
The world-decoder learning rate starts at $2\times10^{-5}$, with the perception rate set to one tenth of it.
After 200 learning-rate warmup steps, a one-epoch cosine schedule ends at one tenth of the initial rate.
The local-objective weight is 0.104701379, calibrated from three training samples using the reg/vel gradient ratio and introduced linearly over 500 updates.

\FloatBarrier
\section{Camera-Mask Epoch-19 Benchmark}
Tables~\ref{stab:camera} and \ref{stab:camera-classes} give the aggregate and class-wise camera-mask scores for the four-GPU model used in the main forecasting and planning benchmarks.
Each horizon has 17 finite occupied semantic classes; free is shown separately.
The future averages are calculated from the supplied two-decimal horizon values.
The reported logger averages, 36.82 mIoU and 60.58 IoU, include 0\,s and are kept separate from the future-only averages.

\begin{evidencetable}
\caption{Epoch-19 camera-mask scores (\%). Occupancy precision and recall are binary occupied/free metrics.}
\label{stab:camera}
\centering\small
\setlength{\tabcolsep}{4pt}
\begin{tabular}{lrrrr}
\toprule
Time & mIoU & IoU & Occ. prec. & Occ. rec. \\
\midrule
0s & 46.67 & 70.17 & 94.91 & 72.91 \\
1s & 37.91 & 62.72 & 93.66 & 65.50 \\
2s & 33.25 & 57.30 & 93.17 & 59.82 \\
3s & 29.47 & 52.11 & 92.67 & 54.35 \\
Future avg. & 33.54 & 57.38 & -- & -- \\
\bottomrule
\end{tabular}
\end{evidencetable}
\begin{evidencetable}
\caption{Epoch-19 camera-mask class IoU (\%) for the main benchmark model.}
\label{stab:camera-classes}
\centering\small
\begin{tabular}{lrrrr}
\toprule
Class & 0s & 1s & 2s & 3s \\
\midrule
Others & 12.83 & 13.06 & 12.11 & 11.14 \\
Barrier & 59.09 & 53.24 & 47.29 & 41.83 \\
Bicycle & 35.26 & 24.04 & 19.16 & 15.79 \\
Bus & 45.85 & 27.77 & 19.13 & 15.06 \\
Car & 54.63 & 33.56 & 27.53 & 23.15 \\
Constr. vehicle & 32.48 & 30.02 & 27.80 & 25.25 \\
Motorcycle & 38.73 & 25.71 & 22.91 & 20.76 \\
Pedestrian & 47.79 & 25.84 & 17.38 & 12.34 \\
Traffic cone & 47.56 & 39.74 & 34.04 & 29.17 \\
Trailer & 41.75 & 35.25 & 30.60 & 27.22 \\
Truck & 44.75 & 30.91 & 26.95 & 23.99 \\
Driveable surface & 65.45 & 61.93 & 58.30 & 54.44 \\
Other flat & 38.77 & 37.50 & 34.91 & 32.04 \\
Sidewalk & 45.64 & 43.86 & 41.07 & 38.04 \\
Terrain & 46.81 & 43.82 & 40.66 & 37.49 \\
Manmade & 68.95 & 59.77 & 53.33 & 47.31 \\
Vegetation & 66.97 & 58.46 & 52.04 & 45.98 \\
Free & 91.88 & 90.01 & 88.70 & 87.43 \\
\bottomrule
\end{tabular}
\end{evidencetable}

\FloatBarrier
\section{Perception and Forecasting Diagnostics}
\label{ssec:diagnostics}
All figures in this section use the epoch-4 checkpoint and one origin from each of 150 scenes, without a camera mask.
The native-frame analysis compares predictions on the same target GT grid.
For a GT class, the four states are both correct, target-perception-only correct, origin-forecast-only correct, and both incorrect.
Their percentages sum to 100\% on that GT support.
They measure semantic correctness, whereas IoU also includes false positives.

Target-time perception $P_h$ uses sensors collected at the target time; forecast $F_h$ uses only origin and historical inputs.
Source error analysis uses $P_0$, with world-location correspondence for static content and same-instance rigid correspondences for objects on a 0.4\,m grid.
Unmatched support remains unknown.
At 3\,s, 56.55\% of occupied GT admits the source correspondence used in the reported source-error analysis.
The 84.93\% error overlap within its matched subset cannot be interpreted as the causal source-error share of all forecast errors.

\begin{evidencefigure}
\centering\includegraphics[width=\textwidth]{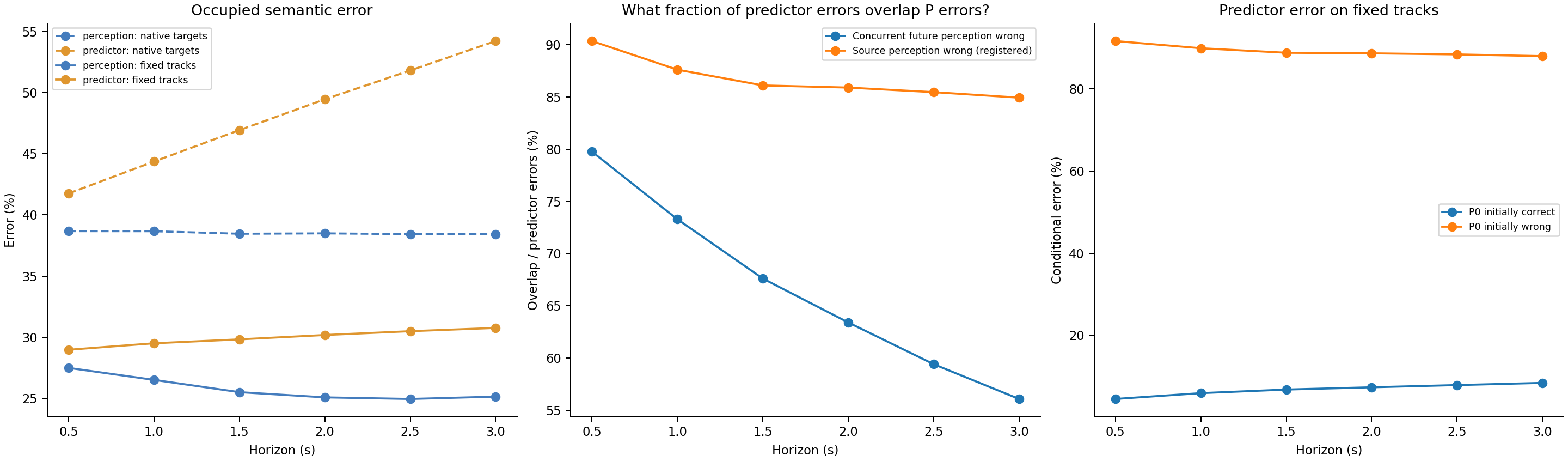}
\caption{Epoch-4 diagnostics on 150 scenes. Native-frame occupied-voxel error, overlap with perception errors, and fixed-correspondence forecasts answer different questions. Target-time perception reads future sensors; source-conditioned statistics use $P_0$. These Gaussian-model diagnostics are separate from the SparseWorld results in the main Figure~2.}
\label{sfig:error-evolution}
\end{evidencefigure}

\begin{evidencefigure}
\centering\includegraphics[width=\textwidth]{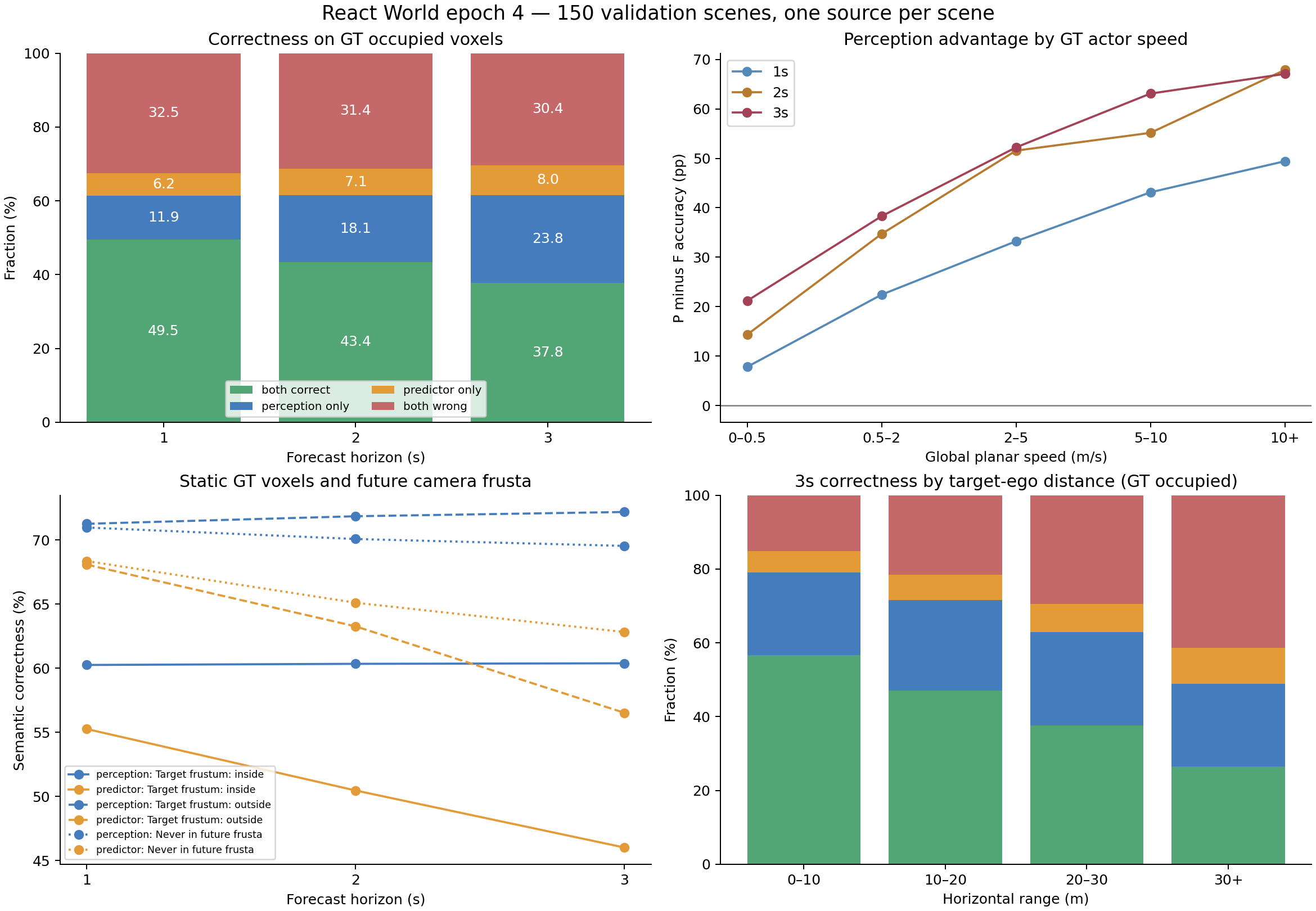}
\caption{Epoch-4 regional overview: native-frame correctness, GT-speed grouping, static regions outside target camera frusta, and distance-dependent correctness. Speed grouping uses GT trajectories; camera frusta are geometric coverage rather than an occlusion estimate.}
\label{sfig:regions}
\end{evidencefigure}

\begin{evidencefigure}
\centering\includegraphics[width=\textwidth]{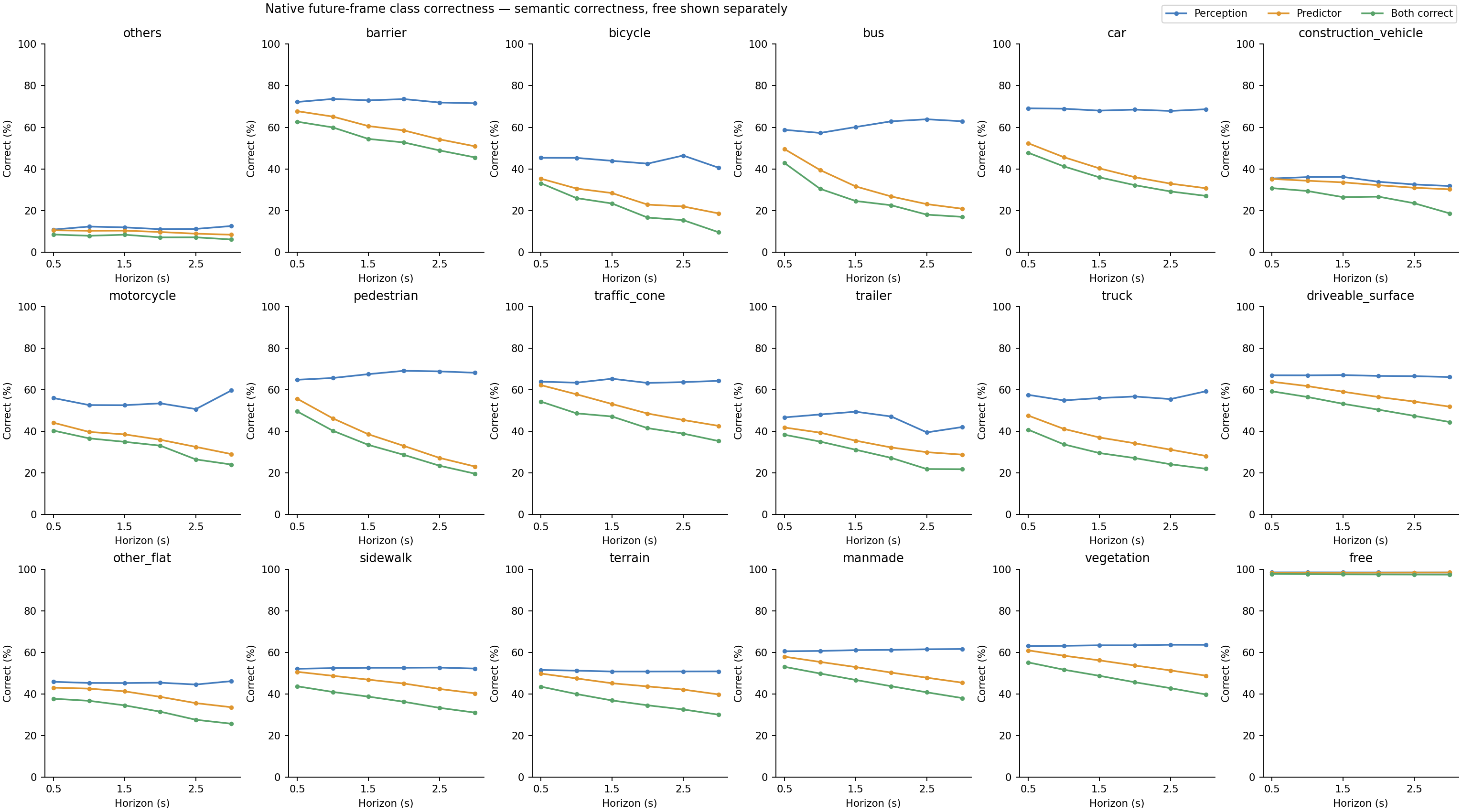}
\caption{Native target-grid, class-specific semantic correctness across forecast horizons. $P_h$ reads target-time sensors; $F_h$ forecasts from the origin. GT support changes with the target frame, and free is displayed separately.}
\label{sfig:class-accuracy}
\end{evidencefigure}

\begin{evidencefigure}
\centering\includegraphics[width=\textwidth]{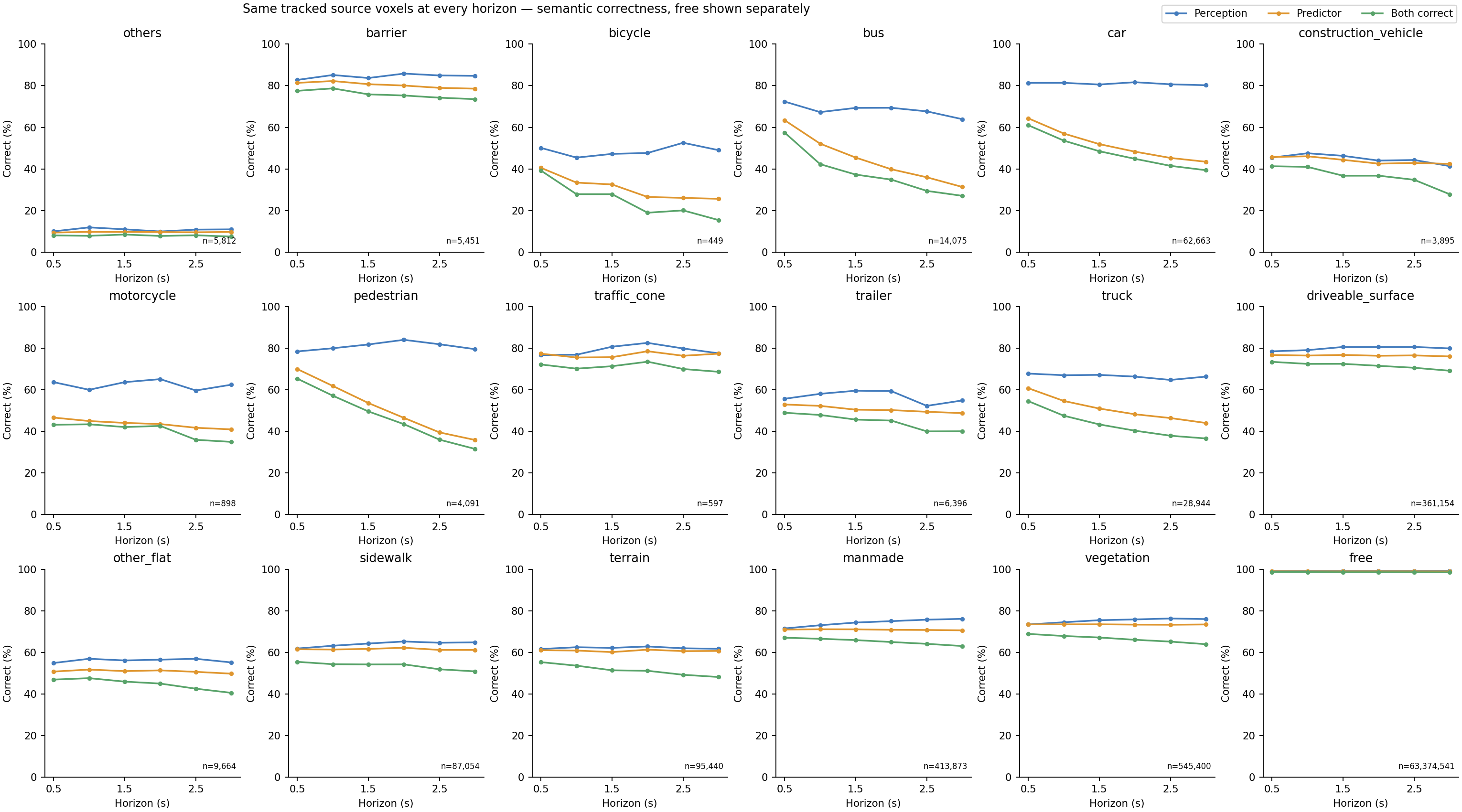}
\caption{Class-specific correctness on a fixed GT correspondence set across all six horizons. Persistent GT interiors are overrepresented; these conditional curves complement native-grid metrics.}
\label{sfig:fixed-accuracy}
\end{evidencefigure}

\begin{evidencefigure}
\centering\includegraphics[width=0.91\textwidth]{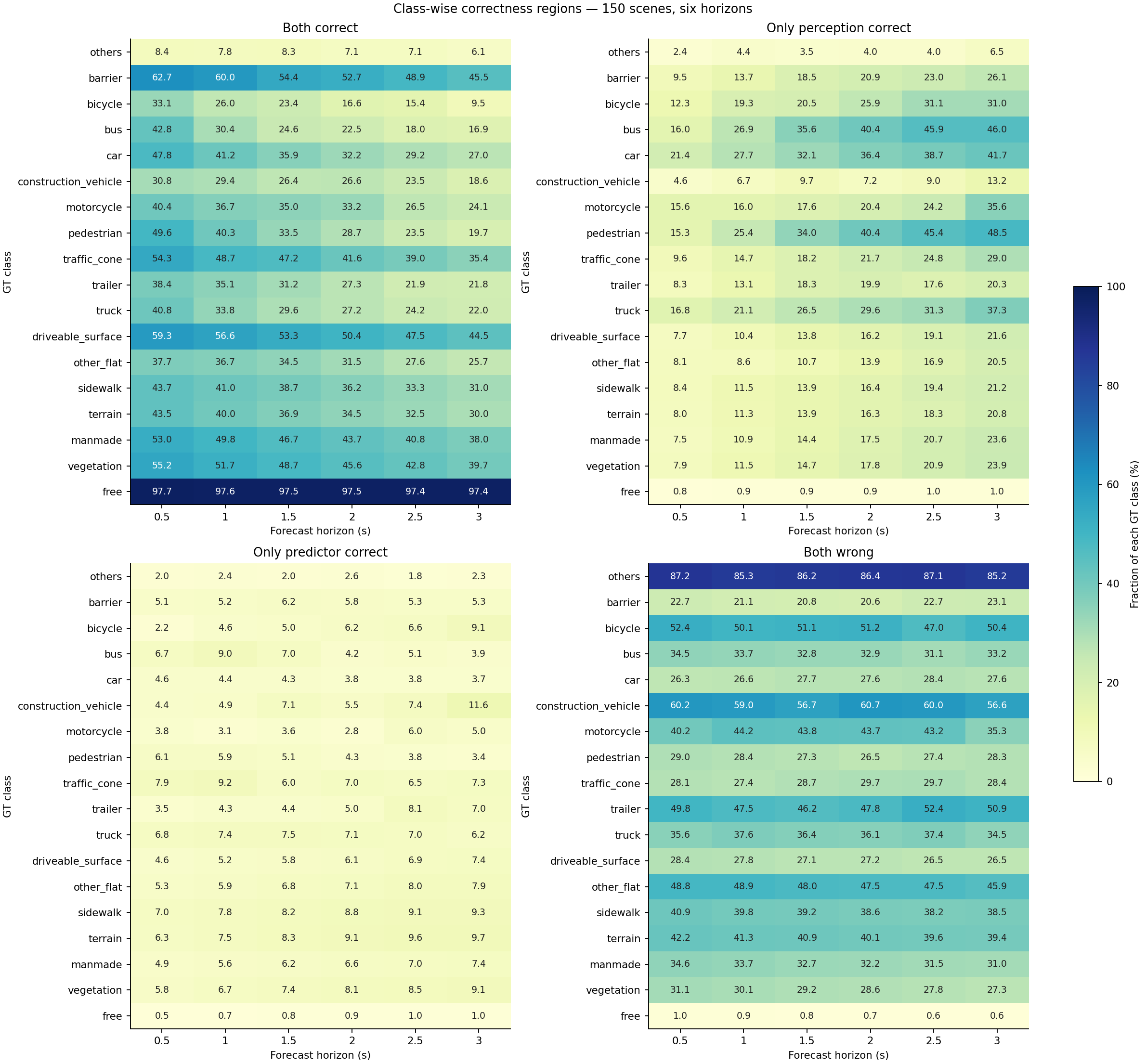}
\caption{The four perception/forecast correctness states by class and horizon on native GT supports. Both-wrong regions and target-perception-only regions have different temporal behavior.}
\label{sfig:four-states}
\end{evidencefigure}

\begin{evidencefigure}
\centering\includegraphics[width=0.96\textwidth]{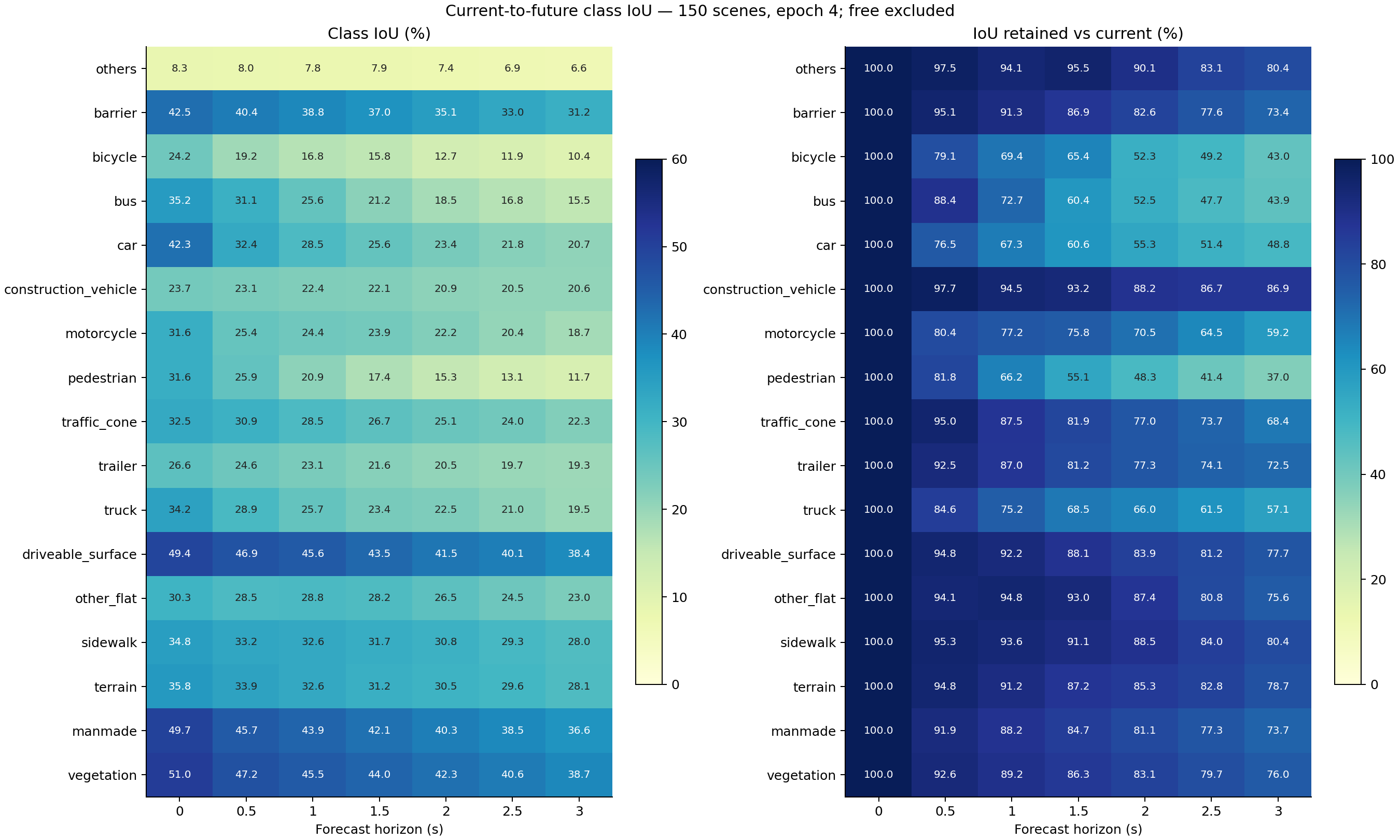}
\caption{Epoch-4 class IoU and fraction of current IoU retained at future horizons, without a camera mask. IoU incorporates false positives and is distinct from GT-class correctness in the preceding figures.}
\label{sfig:iou-decay}
\end{evidencefigure}

\begin{evidencetable}
\caption{Forecast errors among source-correct voxels in the fixed-correspondence cohort (\%). Voxel counts refer to the full fixed cohort for each class, before source-correct conditioning.}
\label{stab:fixed}
\centering\footnotesize
\setlength{\tabcolsep}{4pt}
\begin{tabular}{lrrr}
\toprule
Class & Voxels & 0.5s error & 3s error \\
\midrule
Others & 5812 & 3.82 & 2.18 \\
Barrier & 5451 & 3.06 & 6.64 \\
Bicycle & 449 & 18.02 & 48.20 \\
Bus & 14075 & 16.23 & 58.50 \\
Car & 62663 & 22.64 & 48.39 \\
Constr. vehicle & 3895 & 3.28 & 11.67 \\
Motorcycle & 898 & 28.89 & 38.29 \\
Pedestrian & 4091 & 12.02 & 55.64 \\
Traffic cone & 597 & 3.59 & 6.13 \\
Trailer & 6396 & 9.15 & 22.91 \\
Truck & 28944 & 16.08 & 38.26 \\
Driveable surface & 361154 & 3.09 & 6.07 \\
Other flat & 9664 & 4.64 & 8.48 \\
Sidewalk & 87054 & 5.69 & 8.28 \\
Terrain & 95440 & 6.64 & 8.96 \\
Manmade & 413873 & 3.29 & 5.17 \\
Vegetation & 545400 & 2.62 & 4.07 \\
\bottomrule
\end{tabular}
\end{evidencetable}

\FloatBarrier
\section{Error Types, Regions, and Instance Coverage}
For class $c$, let $M$ denote GT-$c$ predicted free, $H$ GT-free predicted $c$, and $S_{\rm out},S_{\rm in}$ semantic confusion out of and into the class.
The IoU union is $U=TP+M+H+S_{\rm out}+S_{\rm in}$.
The normalized contributions $100M/U$, $100H/U$, and $100(S_{\rm out}+S_{\rm in})/U$ sum to $100-\mathrm{IoU}$.
Their future-minus-current differences therefore sum exactly to the displayed IoU decline.
These are arithmetic error contributions, not additive causal mechanisms.

\begin{evidencefigure}
\centering\includegraphics[width=\textwidth]{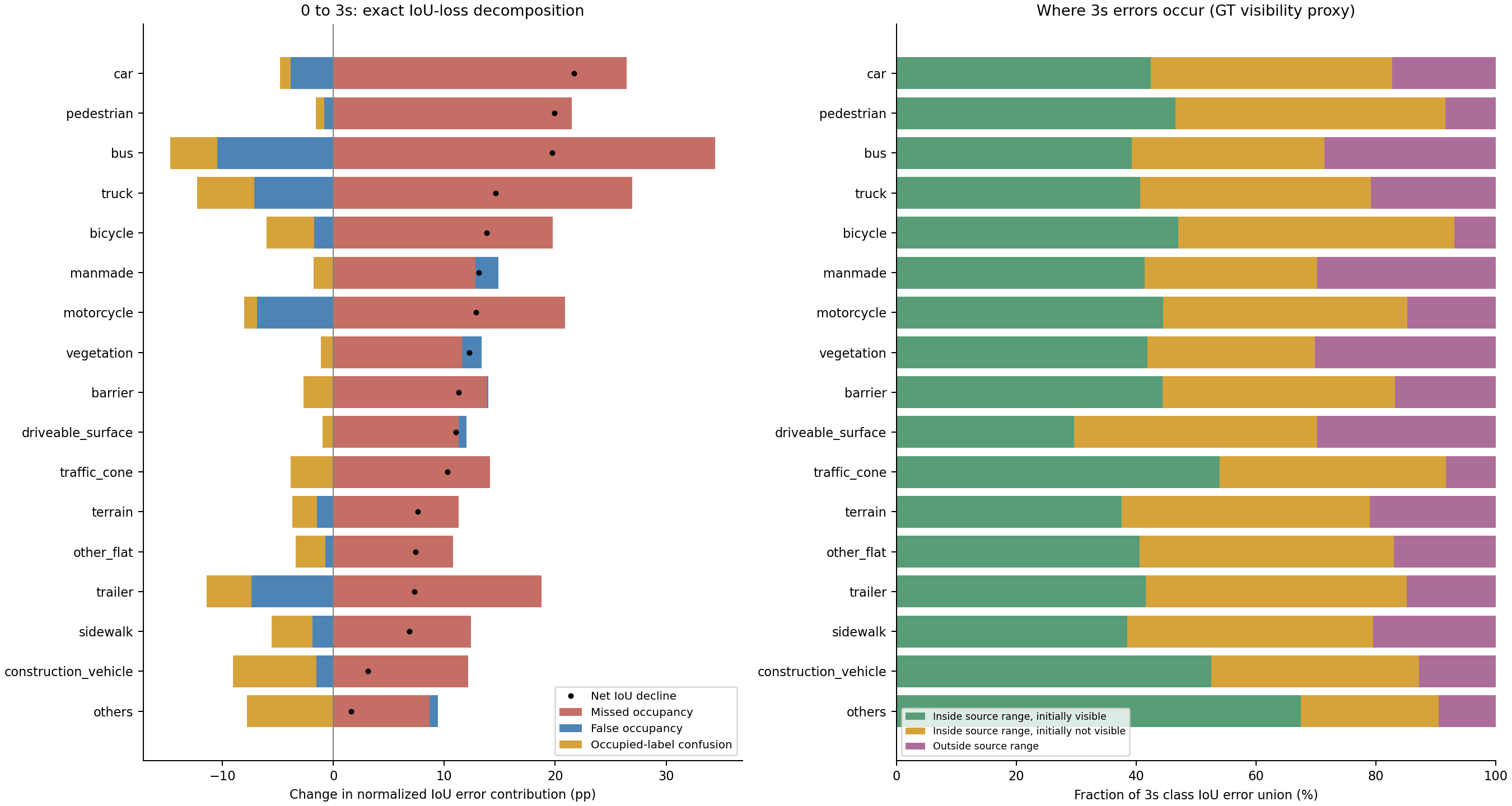}
\caption{Epoch-4 normalized IoU-loss changes and the spatial distribution of 3-second errors. A positive missed-occupancy increase does not imply that false occupancy or semantic confusion is absent. Spatial groups use source GT visibility proxies.}
\label{sfig:error-types}
\end{evidencefigure}

\begin{evidencetable}
\caption{Exact normalized error-contribution changes from 0 to 3\,s, in percentage points. Negative terms denote reduced normalized contributions.}
\centering\footnotesize
\setlength{\tabcolsep}{3pt}
\begin{tabular}{lrrrr}
\toprule
Class & Missed & False & Semantic & Net decline \\
\midrule
Others & +8.67 & +0.74 & -7.79 & 1.62 \\
Barrier & +13.89 & +0.10 & -2.68 & 11.31 \\
Bicycle & +19.79 & -1.75 & -4.25 & 13.80 \\
Bus & +34.42 & -10.46 & -4.22 & 19.74 \\
Car & +26.45 & -3.86 & -0.92 & 21.67 \\
Constr. vehicle & +12.14 & -1.52 & -7.52 & 3.10 \\
Motorcycle & +20.91 & -6.85 & -1.19 & 12.87 \\
Pedestrian & +21.48 & -0.82 & -0.74 & 19.92 \\
Traffic cone & +14.14 & -0.07 & -3.80 & 10.28 \\
Trailer & +18.74 & -7.38 & -4.06 & 7.31 \\
Truck & +26.93 & -7.14 & -5.15 & 14.64 \\
Driveable surface & +11.31 & +0.70 & -0.98 & 11.03 \\
Other flat & +10.77 & -0.73 & -2.65 & 7.39 \\
Sidewalk & +12.40 & -1.89 & -3.66 & 6.84 \\
Terrain & +11.31 & -1.46 & -2.22 & 7.63 \\
Manmade & +12.79 & +2.07 & -1.76 & 13.10 \\
Vegetation & +11.59 & +1.79 & -1.14 & 12.24 \\
\bottomrule
\end{tabular}
\end{evidencetable}

We classify each target voxel by whether its transformed location lies inside the source modeling volume.
This old/new ROI distinction is not equivalent to observed/unobserved content.
Changing the evaluation ROI also changes the IoU support; the additional new-ROI penalty in Table~\ref{stab:roi} is a mask comparison rather than a causal error fraction.

\begin{evidencefigure}
\centering\includegraphics[width=0.91\textwidth]{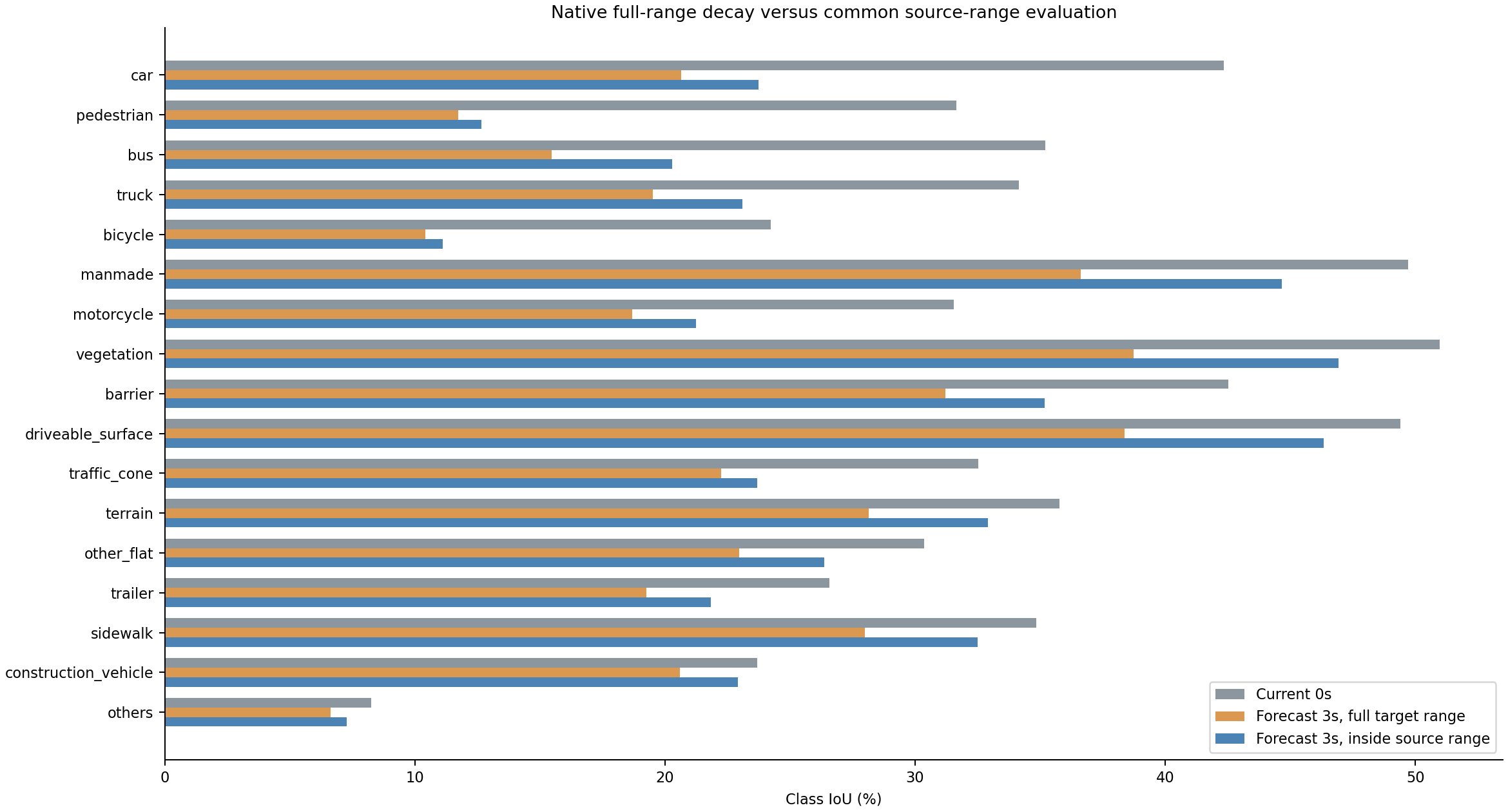}
\caption{Current IoU, 3-second full-grid IoU, and 3-second IoU restricted to the original source range. Object categories can degrade substantially even within the original range; the new-range effect is larger for several static classes.}
\label{sfig:oldroi}
\end{evidencefigure}

\begin{evidencetable}
\caption{Epoch-4 spatial evaluation. New-ROI penalty is old-ROI future IoU minus full-ROI future IoU, not the IoU of the new region itself.}
\label{stab:roi}
\centering\small
\begin{tabular}{lrrrr}
\toprule
Class & Current & 3s full & 3s old ROI & New-ROI penalty \\
\midrule
Others & 8.25 & 6.63 & 7.28 & 0.65 \\
Barrier & 42.52 & 31.20 & 35.18 & 3.97 \\
Bicycle & 24.23 & 10.43 & 11.12 & 0.69 \\
Bus & 35.21 & 15.47 & 20.29 & 4.82 \\
Car & 42.33 & 20.66 & 23.74 & 3.09 \\
Constr. vehicle & 23.68 & 20.58 & 22.92 & 2.34 \\
Motorcycle & 31.56 & 18.68 & 21.23 & 2.55 \\
Pedestrian & 31.64 & 11.72 & 12.66 & 0.94 \\
Traffic cone & 32.53 & 22.25 & 23.69 & 1.44 \\
Trailer & 26.57 & 19.26 & 21.84 & 2.58 \\
Truck & 34.16 & 19.52 & 23.09 & 3.57 \\
Driveable surface & 49.40 & 38.37 & 46.33 & 7.95 \\
Other flat & 30.35 & 22.96 & 26.37 & 3.41 \\
Sidewalk & 34.84 & 27.99 & 32.50 & 4.51 \\
Terrain & 35.77 & 28.14 & 32.91 & 4.77 \\
Manmade & 49.71 & 36.62 & 44.67 & 8.05 \\
Vegetation & 50.96 & 38.72 & 46.93 & 8.20 \\
\bottomrule
\end{tabular}
\end{evidencetable}

For object oracles, GT same-class intersections anchor instance assignments; other same-class predictions are associated near the GT actor path.
Ambiguous associations within 0.4\,m are excluded.
The main cohort requires at least ten GT voxels at 0/1/2/3\,s, at most 20\% association ambiguity, and at least three correctly predicted source GT voxels.
Future object loss is allowed.
Translation is searched over $\pm30$\,m in $x,y$ and $\pm2$\,m in $z$ on the grid; the direction/scale oracle also uses PCA and GT-axis extent, with scale limited to $[0.5,2]$.
These GT-assisted operations diagnose recoverable differences and are not predictor modules.

\begin{evidencefigure}
\centering\includegraphics[width=\textwidth]{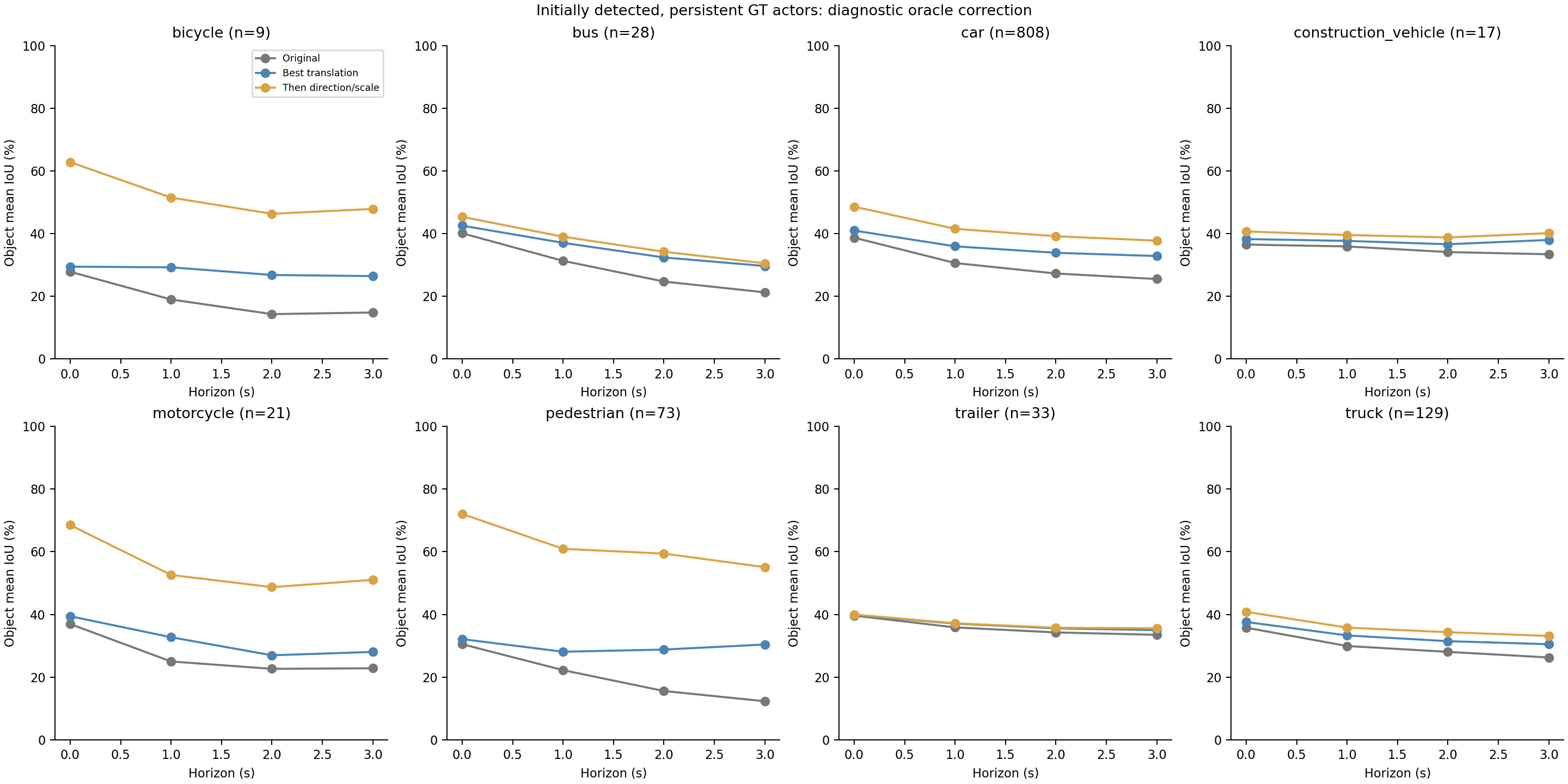}
\caption{Initially detected persistent objects under raw, best-translation, and direction/scale-corrected evaluation. Category-specific sample counts are shown in each panel. Residual error after correction can include missing content, semantics, association, and voxelization.}
\label{sfig:oracle}
\end{evidencefigure}

\begin{evidencetable}
\caption{Mean object IoU (\%) for the initially detected persistent cohort, matching Fig.~\ref{sfig:oracle}. Trans. is the translation oracle; direction/scale correction is applied after translation.}
\centering\small
\begin{tabular}{lrrrrrr}
\toprule
Class & $N$ & Raw 0s & Raw 3s & Trans. 0s & Trans. 3s & Dir./scale 3s \\
\midrule
Bicycle & 9 & 27.84 & 14.85 & 29.47 & 26.45 & 47.88 \\
Bus & 28 & 40.12 & 21.29 & 42.54 & 29.68 & 30.54 \\
Car & 808 & 38.71 & 25.52 & 40.98 & 32.86 & 37.75 \\
Constr. vehicle & 17 & 36.51 & 33.42 & 38.27 & 37.99 & 40.14 \\
Motorcycle & 21 & 36.95 & 22.84 & 39.44 & 28.06 & 51.04 \\
Pedestrian & 73 & 30.52 & 12.33 & 32.14 & 30.42 & 55.08 \\
Trailer & 33 & 39.64 & 33.51 & 39.84 & 35.01 & 35.60 \\
Truck & 129 & 35.78 & 26.28 & 37.61 & 30.51 & 33.15 \\
\bottomrule
\end{tabular}
\end{evidencetable}

\begin{evidencefigure}
\centering\includegraphics[width=\textwidth]{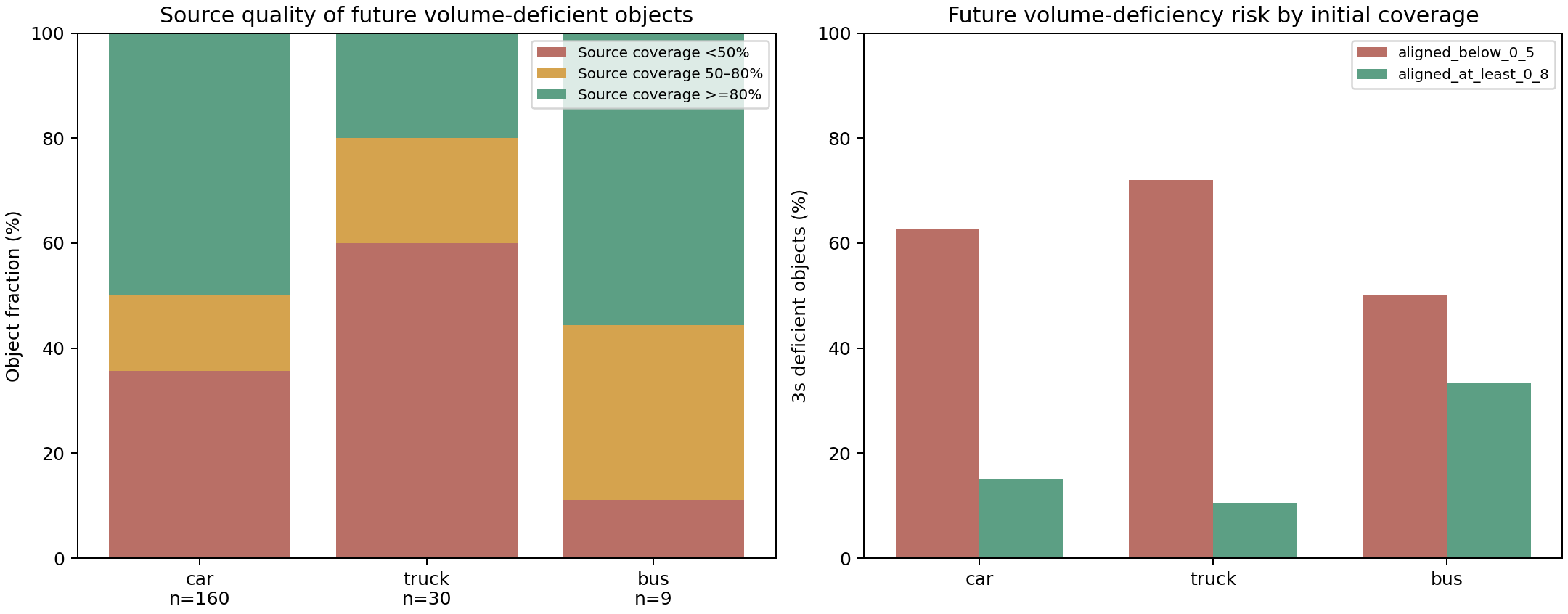}
\caption{Initial quality and later coverage deficits in the epoch-4 object analysis. Left: source aligned coverage among future volume-deficient objects. Right: future failure rates conditioned on source coverage. These are associations within the stated cohort.}
\label{sfig:coverage}
\end{evidencefigure}

For 160 future volume-deficient cars in the 808-object initially detected cohort, 35.62\% already have source aligned coverage below 50\%, while 50.00\% have source coverage at least 80\%.
For trucks the corresponding percentages are 60.00\% and 20.00\% among 30 future-deficient instances.
Including initially missed persistent instances increases the association with source deficits.
Initial incompleteness and later degradation therefore coexist.

\FloatBarrier
\section{Complete Branch Interventions}
The eight branch combinations are \texttt{none}, \texttt{reg}, \texttt{vel}, \texttt{reg\_vel}, \texttt{cls}, \texttt{reg\_cls}, \texttt{vel\_cls}, and \texttt{full}.
Six additional interventions isolate direct replay effects, source-category gating, class distribution, and semantic mass.
For direct replay, updates are removed from outputs while the full model's hidden trajectory and branch increments are retained.
The class-distribution-only and mass-only variants use the original geometry.
The 14 variants and their mIoUs are given in Table~\ref{stab:variants}.
Main Table 3 presents the eight core combinations at 1/2/3\,s; Table~\ref{stab:branch-conditional} gives the conditional branch effects and their intervals.

\begin{evidencetable}
\caption{All 14 epoch-4 interventions, no camera mask, 150 shared source states. These are inference interventions on a trained checkpoint.}
\label{stab:variants}
\centering\small
\begin{tabular}{lrrrrrr}
\toprule
Variant & 0.5s & 1s & 1.5s & 2s & 2.5s & 3s \\
\midrule
none & 29.96 & 27.38 & 25.72 & 24.27 & 22.97 & 21.72 \\
reg & 30.25 & 27.65 & 25.98 & 24.46 & 23.14 & 21.84 \\
vel & 30.57 & 28.34 & 26.57 & 24.95 & 23.48 & 22.17 \\
reg\_vel & 30.70 & 28.51 & 26.79 & 25.12 & 23.63 & 22.27 \\
cls & 29.42 & 26.70 & 24.89 & 23.37 & 22.07 & 20.78 \\
reg\_cls & 29.75 & 27.18 & 25.47 & 23.94 & 22.61 & 21.30 \\
vel\_cls & 30.63 & 28.49 & 26.59 & 25.00 & 23.49 & 22.21 \\
full & 30.92 & 28.94 & 27.23 & 25.63 & 24.19 & 22.92 \\
direct\_no\_reg & 30.63 & 28.49 & 26.59 & 24.99 & 23.48 & 22.18 \\
direct\_no\_vel & 29.75 & 27.17 & 25.48 & 24.00 & 22.68 & 21.40 \\
direct\_no\_cls & 30.69 & 28.51 & 26.79 & 25.11 & 23.60 & 22.23 \\
full\_initial\_gate & 30.92 & 28.93 & 27.25 & 25.66 & 24.22 & 22.94 \\
cls\_distribution\_only & 30.32 & 27.67 & 25.72 & 23.83 & 22.25 & 20.86 \\
cls\_mass\_only & 30.59 & 28.07 & 25.56 & 23.30 & 21.57 & 20.16 \\
\bottomrule
\end{tabular}
\end{evidencetable}

\begin{evidencetable}
\caption{Conditional mIoU effect of retaining each branch in the full model, in percentage points. Effects use the fixed epoch-4 checkpoint and are non-additive. Intervals are paired scene-bootstrap estimates.}
\label{stab:branch-conditional}
\centering\small
\begin{tabular}{lrrrrr}
\toprule
Branch & 0.5s & 1s & 2s & 3s & 3s 95\% CI \\
\midrule
reg & +0.29 & +0.44 & +0.63 & +0.71 & [0.56, 0.87] \\
vel & +1.17 & +1.76 & +1.69 & +1.62 & [1.28, 1.96] \\
cls & +0.23 & +0.43 & +0.50 & +0.65 & [0.43, 0.88] \\
\bottomrule
\end{tabular}
\end{evidencetable}

\begin{evidencefigure}
\centering\includegraphics[width=\textwidth]{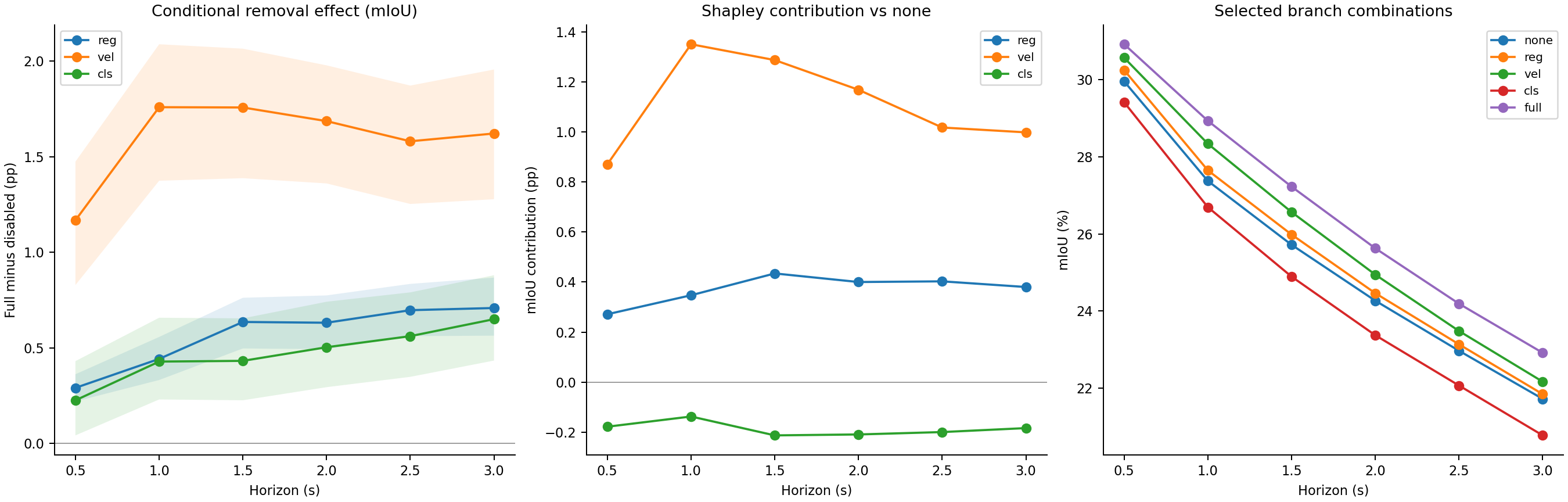}
\caption{Geometry and semantics interact during rollout. Left: conditional branch effects in the full model; middle: Shapley effects averaged across branch contexts; right: selected branch combinations. Bands denote paired scene-bootstrap intervals over the 150-scene diagnostic sample.}
\label{sfig:branch-overview}
\end{evidencefigure}

\begin{evidencefigure}
\centering\includegraphics[width=\textwidth]{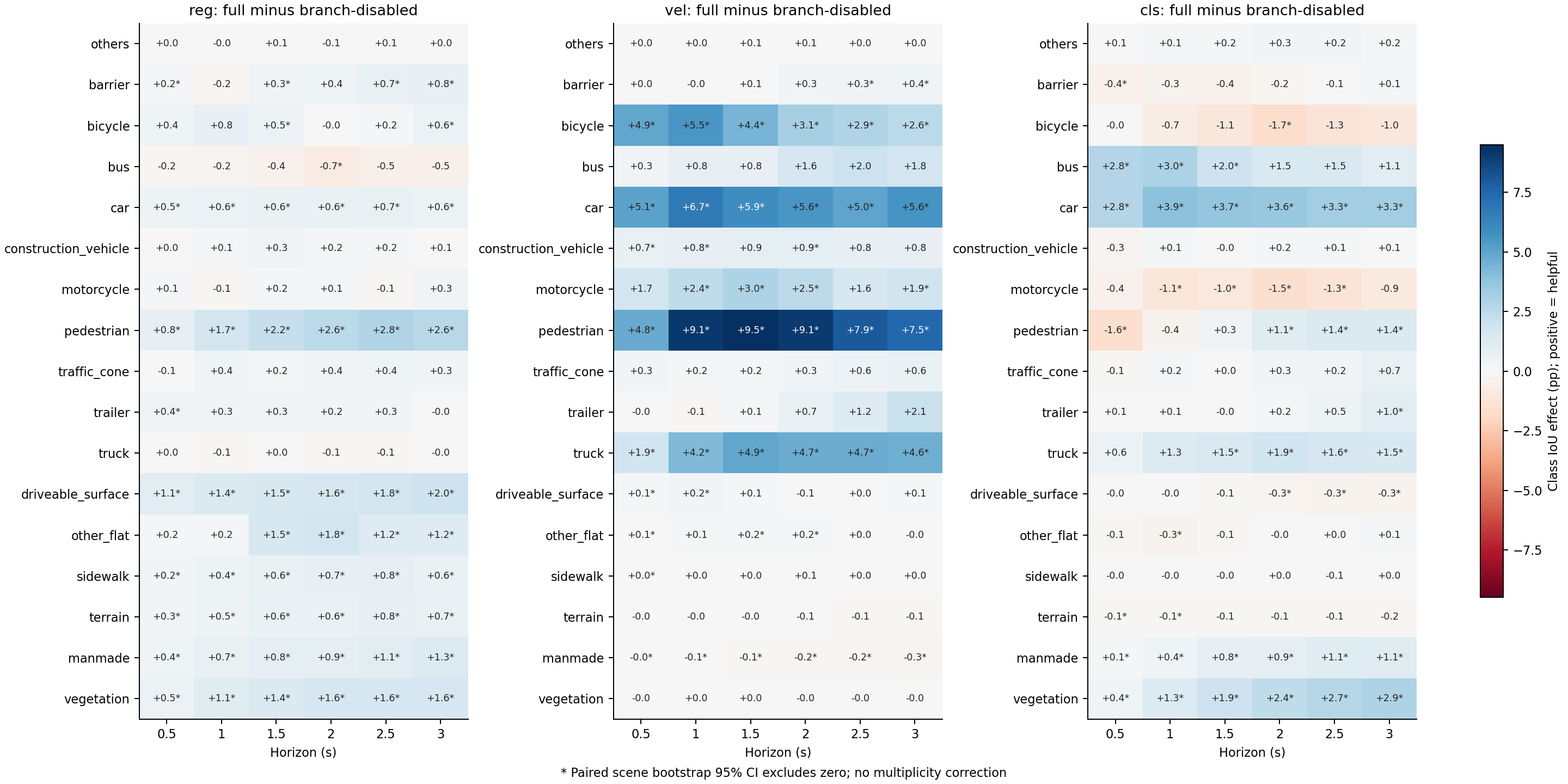}
\caption{Class- and horizon-specific conditional effects of retaining reg, vel, or cls. Positive values mean full-model IoU is higher than when the branch is disabled. Asterisks mark unadjusted paired intervals excluding zero.}
\label{sfig:branch-classes}
\end{evidencefigure}

\begin{evidencetable}
\caption{Three-second class IoU differences between the full model and branch deletion (percentage points). Interventions act scene-wide, so a GT-class effect is not attributable solely to Gaussians with that predicted class.}
\centering\footnotesize
\begin{tabular}{lrrr}
\toprule
Class & $\Delta$reg & $\Delta$vel & $\Delta$cls \\
\midrule
Others & +0.01 & +0.02 & +0.20 \\
Barrier & +0.81 & +0.42 & +0.12 \\
Bicycle & +0.58 & +2.56 & -1.04 \\
Bus & -0.50 & +1.83 & +1.08 \\
Car & +0.55 & +5.56 & +3.27 \\
Constr. vehicle & +0.07 & +0.79 & +0.07 \\
Motorcycle & +0.32 & +1.90 & -0.94 \\
Pedestrian & +2.61 & +7.46 & +1.38 \\
Traffic cone & +0.27 & +0.60 & +0.72 \\
Trailer & -0.03 & +2.08 & +1.02 \\
Truck & -0.01 & +4.64 & +1.48 \\
Driveable surface & +2.00 & +0.08 & -0.33 \\
Other flat & +1.19 & +0.00 & +0.10 \\
Sidewalk & +0.65 & +0.02 & +0.05 \\
Terrain & +0.69 & -0.11 & -0.18 \\
Manmade & +1.28 & -0.29 & +1.14 \\
Vegetation & +1.56 & +0.00 & +2.91 \\
Free & +0.46 & +0.21 & -0.16 \\
\bottomrule
\end{tabular}
\end{evidencetable}

The three-branch Shapley allocation averages marginal effects over all six branch-addition orders.
Its 3-second reg/vel/cls values are approximately +0.38/+1.00/$-0.18$ points, summing to full minus persistence.
The cls interval spans zero in that allocation, while its conditional effect in the full model is positive.
These different estimands explain why a small average allocation does not justify removing a branch.

\FloatBarrier
\begin{evidencefigure}
\centering\includegraphics[width=0.96\textwidth]{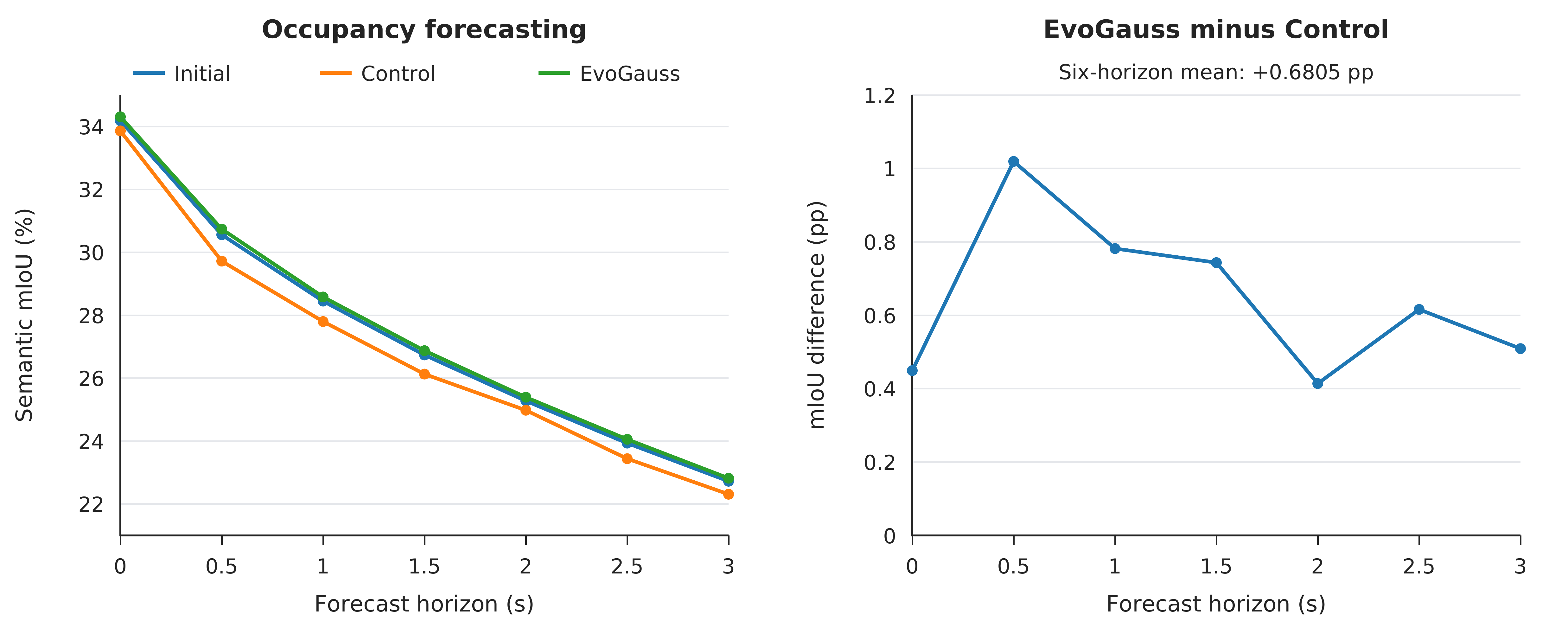}
\caption{Aggregate local-consistency comparison corresponding to main Table 4. Left: the initial checkpoint, corrected Control scores, and \method; right: point differences between the two models. The largest future difference occurs at 0.5\,s.}
\label{sfig:local-overall}
\end{evidencefigure}

\section{Class and Region Results of Paired Continuation}
This section retains the original Control evaluation, before the aggregate score update in main Table 4.
Its class-wise and regional differences retain their original evaluation identity and are not recomputed from the corrected aggregate means.
The local and control arms each continue epoch 4 for one complete epoch with identical samples and augmentations.
All results in this section use 4,219 validation origins and no camera mask.
Table~\ref{stab:local-classes} gives full 3-second class results, and Table~\ref{stab:local-deltas} gives the six-horizon differences.

\begin{evidencetable}
\caption{Three-second IoU (\%) and local-minus-control difference (pp) in the earlier paired continuation. Class intervals are exploratory.}
\label{stab:local-classes}
\centering\footnotesize
\setlength{\tabcolsep}{2.5pt}
\begin{tabular}{lrrrr}
\toprule
Class & Control & Local & $\Delta$ & 95\% CI \\
\midrule
Others & 6.56 & 6.53 & -0.028 & [-0.096, 0.029] \\
Barrier & 30.41 & 30.53 & +0.118 & [0.042, 0.199] \\
Bicycle & 12.84 & 12.83 & -0.009 & [-0.187, 0.172] \\
Bus & 14.33 & 14.57 & +0.237 & [-0.041, 0.532] \\
Car & 19.74 & 20.27 & +0.533 & [0.390, 0.679] \\
Constr. vehicle & 17.83 & 17.80 & -0.034 & [-0.152, 0.068] \\
Motorcycle & 18.71 & 18.87 & +0.159 & [-0.107, 0.445] \\
Pedestrian & 11.49 & 11.77 & +0.280 & [0.146, 0.427] \\
Traffic cone & 20.26 & 20.50 & +0.243 & [0.069, 0.405] \\
Trailer & 18.62 & 18.64 & +0.026 & [-0.461, 0.410] \\
Truck & 19.84 & 20.19 & +0.342 & [0.157, 0.529] \\
Driveable surface & 39.49 & 39.57 & +0.080 & [0.044, 0.117] \\
Other flat & 24.41 & 24.49 & +0.075 & [0.008, 0.148] \\
Sidewalk & 27.86 & 27.91 & +0.050 & [0.023, 0.078] \\
Terrain & 27.09 & 27.06 & -0.025 & [-0.055, 0.005] \\
Manmade & 37.48 & 37.55 & +0.066 & [0.048, 0.082] \\
Vegetation & 38.83 & 38.84 & +0.013 & [-0.001, 0.027] \\
Free & 95.90 & 95.91 & +0.007 & [0.005, 0.009] \\
\bottomrule
\end{tabular}
\end{evidencetable}

\begin{evidencetable}
\caption{All 17 occupied-class local-minus-control IoU differences across six future horizons, in percentage points.}
\label{stab:local-deltas}
\centering\small
\begin{tabular}{lrrrrrr}
\toprule
Class & 0.5s & 1s & 1.5s & 2s & 2.5s & 3s \\
\midrule
Others & -0.024 & -0.027 & -0.032 & -0.024 & -0.034 & -0.028 \\
Barrier & +0.219 & +0.217 & +0.183 & +0.144 & +0.127 & +0.118 \\
Bicycle & +0.125 & -0.004 & -0.020 & +0.074 & -0.004 & -0.009 \\
Bus & +0.687 & +0.431 & +0.385 & +0.273 & +0.297 & +0.237 \\
Car & +1.420 & +0.899 & +0.776 & +0.668 & +0.621 & +0.533 \\
Constr. vehicle & +0.001 & -0.069 & -0.043 & -0.060 & -0.058 & -0.034 \\
Motorcycle & -0.022 & +0.104 & +0.051 & +0.086 & +0.118 & +0.159 \\
Pedestrian & +0.357 & +0.355 & +0.307 & +0.333 & +0.337 & +0.280 \\
Traffic cone & +0.162 & +0.145 & +0.195 & +0.247 & +0.197 & +0.243 \\
Trailer & +0.194 & +0.237 & +0.182 & +0.025 & +0.042 & +0.026 \\
Truck & +0.737 & +0.515 & +0.456 & +0.385 & +0.355 & +0.342 \\
Driveable surface & +0.055 & +0.053 & +0.075 & +0.119 & +0.119 & +0.080 \\
Other flat & +0.085 & +0.086 & +0.067 & +0.058 & +0.073 & +0.075 \\
Sidewalk & +0.037 & +0.037 & +0.048 & +0.041 & +0.045 & +0.050 \\
Terrain & +0.000 & -0.011 & -0.004 & -0.020 & -0.018 & -0.025 \\
Manmade & +0.025 & +0.022 & +0.017 & +0.022 & +0.040 & +0.066 \\
Vegetation & +0.011 & +0.003 & +0.001 & -0.003 & +0.009 & +0.013 \\
\bottomrule
\end{tabular}
\end{evidencetable}

\begin{evidencefigure}
\centering\includegraphics[width=0.88\textwidth]{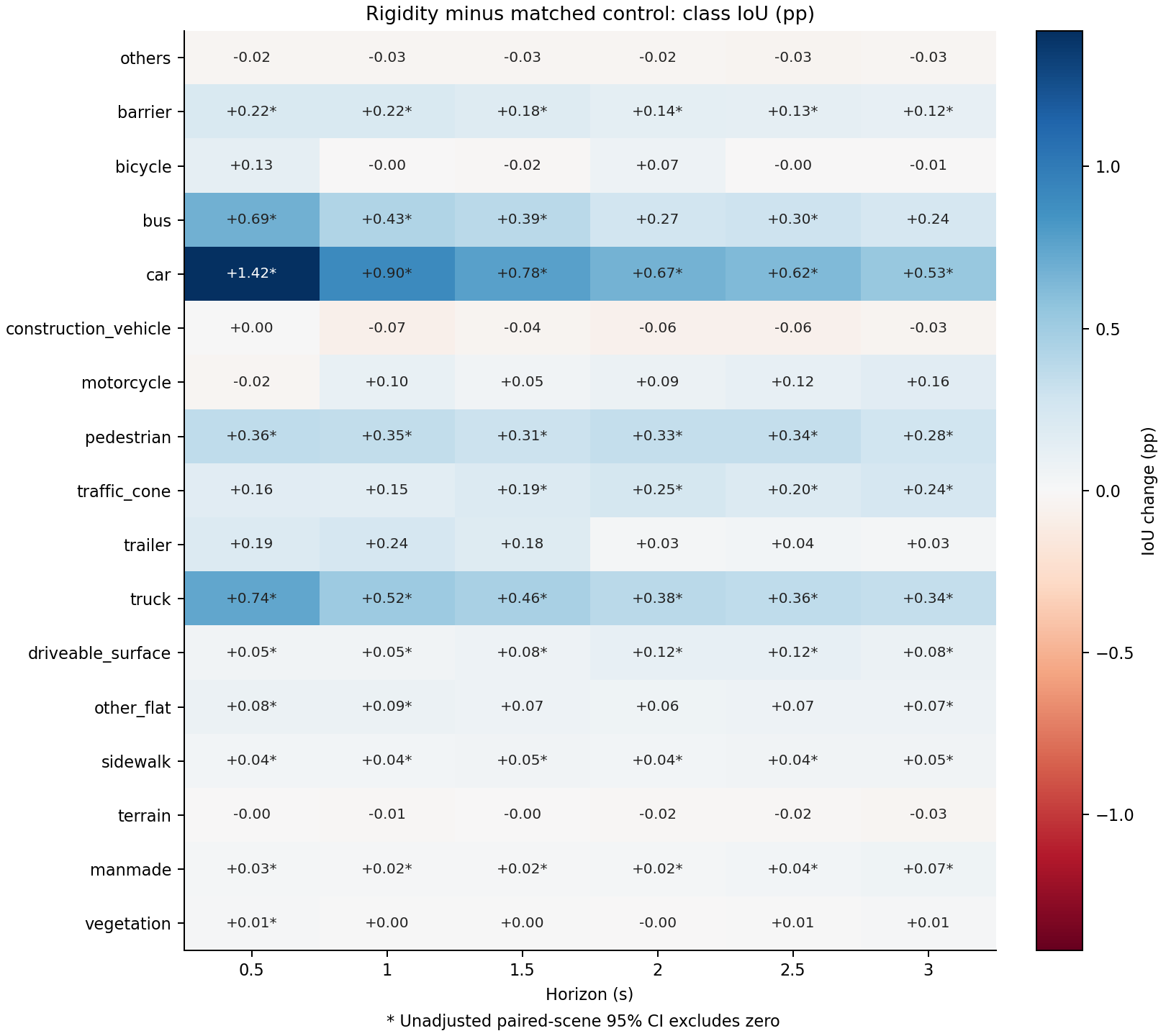}
\caption{Class/horizon effects of the local objective in the earlier paired continuation. Asterisks indicate unadjusted scene-paired 95\% intervals excluding zero. The strongest improvements in this run occur in several object classes and near horizons.}
\label{sfig:local-classes}
\end{evidencefigure}

\begin{evidencetable}
\caption{Static-category follow-up at 3\,s. Full $\Delta$IoU is the whole-grid change; all other columns refer to the new ROI. Miss is the fraction of GT-class voxels predicted free, in percent. The intervals for all six missed-occupancy changes cross zero.}
\label{stab:static}
\centering\small
\begin{tabular}{lrrrrr}
\toprule
Class & Full $\Delta$IoU & Miss ctrl. & Miss local & IoU ctrl. & IoU local \\
\midrule
Driveable surface & +0.080 & 92.88 & 92.94 & 5.37 & 5.32 \\
Other flat & +0.075 & 93.62 & 93.83 & 0.99 & 1.03 \\
Sidewalk & +0.050 & 94.81 & 94.80 & 2.37 & 2.42 \\
Terrain & -0.025 & 95.94 & 96.02 & 2.18 & 2.22 \\
Manmade & +0.066 & 95.56 & 95.58 & 3.71 & 3.71 \\
Vegetation & +0.013 & 94.03 & 94.02 & 5.20 & 5.22 \\
\bottomrule
\end{tabular}
\end{evidencetable}

The local geometric coefficient for static classes is 0.1, versus 1 for vehicle-body categories.
Actual gradient magnitude also depends on strain and edge support, so the coefficient ratio is not an exact gradient ratio.
The regularizer neither creates source neighbors in unsupported regions nor directly constrains the rendered semantic/free distribution.
The small whole-grid IoU gains of several static classes therefore coexist with essentially unchanged new-region missed occupancy.

\FloatBarrier
\section{SparseWorld Baseline Analysis}
\label{sec:sparseworld-analysis}
This study uses the fixed official SparseWorld checkpoint, independently of the Gaussian-model diagnostics and continuation experiments.
Forecasting $F_h$ receives five frames ending at the source time, while perception $P_h$ receives five frames ending at the target time.
Both paths use the same frozen weights, FP32 evaluation, native renderer and postprocessing, and the same target ego grid.
Target-time perception is a diagnostic with future observations.

The full-coverage study includes all 700 training and 150 validation scenes.
The validation 1/2/3\,s comparisons contain 5,119/4,819/4,519 origins, requiring four real history frames and the corresponding future labels.
No visibility mask is used in the tables below.
These local diagnostics retain their full-coverage protocol separately from the published benchmark rows in the main comparison.

\begin{evidencetable}
\caption{SparseWorld perception and forecasting on the full validation coverage. Brackets give 95\% scene-bootstrap intervals from 2,000 paired replicates. Fast objects have GT speed at least 2\,m/s; accuracy is over their GT occupied voxels.}
\label{stab:sparseworld-regions}
\centering\small
\setlength{\tabcolsep}{3pt}
\begin{tabular}{lrrr}
\toprule
Metric & 1s & 2s & 3s \\
\midrule
Perception mIoU (\%) & 17.99 [17.15, 18.72] & 17.97 [17.11, 18.72] & 17.92 [17.05, 18.68] \\
Forecast mIoU (\%) & 14.73 [14.00, 15.36] & 13.06 [12.37, 13.67] & 11.50 [10.82, 12.05] \\
Fast-object perception acc. (\%) & 59.96 [56.15, 63.70] & 59.75 [55.90, 63.43] & 59.66 [55.71, 63.46] \\
Fast-object forecast acc. (\%) & 42.07 [38.52, 45.68] & 25.66 [22.66, 28.72] & 15.93 [13.50, 18.56] \\
Fast-object P$-$F (pp) & 17.89 [16.61, 19.26] & 34.08 [31.74, 36.43] & 43.73 [40.57, 46.73] \\
\bottomrule
\end{tabular}
\end{evidencetable}

The perception branch remains near 18 mIoU even with target-time observations.
The growing fast-object gap isolates an additional forecast deficit under the same target support.
It does not by itself assign that deficit to deformation, because pose, missing occupancy, semantic errors, and changing observational support also affect the predictions.

We track the raw points decoded from history-bound queries, retaining points even when confidence or geometric filtering removes them from the final occupancy.
Internal pair-distance statistics are invariant to common rigid motion and point permutation.
The history-bound cohort covers 64.91\% of fast GT voxels at 3\,s.
Within this cohort, the recovered rigid component accounts for 87.88\% [85.24, 90.08] of the geometric difference from the transported current template, so pose error remains substantial alongside internal structural drift.

\begin{evidencetable}
\caption{SparseWorld raw-query and shape-template diagnostics. Coverage uses all fast GT as its denominator; pair-distance change uses history-bound support; template rows use the stricter GT-comparable subset. Support columns give the 3\,s GT-voxel denominator and scene count for each row.}
\label{stab:sparseworld-geometry}
\centering\small
\setlength{\tabcolsep}{3pt}
\begin{tabular}{lrrrrr}
\toprule
Metric & 1s & 2s & 3s & 3s GT voxels & 3s scenes \\
\midrule
Tracked fast-GT coverage (\%) & 78.90 & 72.52 & 64.91 & 2,448,191 & 144 \\
Internal pair-distance change (m) & 0.822 & 1.646 & 2.600 & 1,589,062 & 136 \\
Current-shape template IoU (\%) & 33.86 & 34.46 & 34.88 & 1,350,115 & 133 \\
Aligned forecast IoU (\%) & 26.59 & 21.76 & 17.06 & 1,350,115 & 133 \\
Template advantage (pp) & 7.28 & 12.69 & 17.83 & 1,350,115 & 133 \\
\bottomrule
\end{tabular}
\end{evidencetable}

For the shape comparison, current predicted point sets are transported with GT instance motion to form a shape-preserving template.
Actual future point sets are aligned to that template with a finite rigid search, and both are evaluated against future GT.
The subset requires at least 20 current/future GT voxels and excludes truncated boxes.
At 3\,s, the template advantage is 17.83 points with paired interval [16.36, 19.50], over 1,350,115 GT voxels from 133 scenes.
This difference motivates a structural training objective while retaining template-initialization and alignment-search effects in its interpretation.

\clearpage
\section{Benchmark Protocol and Source Notes}
Main Table 1 presents selected sensor-input comparisons. Table~\ref{stab:benchmark-full} gives the complete comparison, separating GT-occupancy input from sensor input and retaining only the DINOv3-Base SparseWorld-TC-Large$^*$ configuration.

\begin{evidencetable}
\caption{Complete 4D occupancy forecasting comparison on Occ3D-nuScenes. Avg. uses 1/2/3\,s. CM denotes camera masking (Y/N: on/off; NR: unverified). GT-occupancy inputs and sensor inputs are separated.}
\label{stab:benchmark-full}
\centering\small
\setlength{\tabcolsep}{2.5pt}
\begin{tabular}{@{}llcrrrrrrrrr@{}}
\toprule
\multirow{2}{*}{Method} & \multirow{2}{*}{Input} & \multirow{2}{*}{CM} & \multicolumn{4}{c}{Semantic mIoU (\%) $\uparrow$} & \multicolumn{4}{c}{Geometric IoU (\%) $\uparrow$} & \multirow{2}{*}{FPS $\uparrow$} \\
\cmidrule(lr){4-7}\cmidrule(lr){8-11}
& & & 1s & 2s & 3s & Avg. & 1s & 2s & 3s & Avg. & \\
\midrule
OccWorld-O~\cite{supp-occworld} & Occ GT & NR & 25.78 & 15.14 & 10.51 & 17.14 & 34.63 & 25.07 & 20.18 & 26.63 & 18.00 \\
OccLLaMA-O~\cite{supp-occllama} & Occ GT & NR & 25.05 & 19.49 & 15.26 & 19.93 & 34.56 & 28.53 & 24.41 & 29.17 & -- \\
RenderWorld~\cite{supp-renderworld} & Occ GT & NR & 28.69 & 18.89 & 14.83 & 20.80$^{\dagger}$ & 37.74 & 28.41 & 24.08 & 30.08 & -- \\
Occ-LLM~\cite{supp-occllm} & Occ GT & NR & 24.02 & 21.65 & 17.29 & 20.99 & 36.65 & 32.14 & 28.77 & 32.52$^{\dagger}$ & -- \\
DFIT-OccWorld~\cite{supp-dfit} & Occ GT & NR & 31.68 & 21.29 & 15.19 & 22.71 & 40.28 & 31.24 & 25.29 & 32.27 & -- \\
DOME~\cite{supp-dome} & Occ GT & NR & 35.11 & 25.89 & 20.29 & 27.10 & 43.99 & 35.36 & 29.74 & 36.36 & 6.54 \\
UniScene~\cite{supp-uniscene} & Occ GT & NR & 35.37 & 29.59 & 25.08 & 31.76$^{\ddagger}$ & 38.34 & 32.70 & 29.09 & 34.84$^{\ddagger}$ & -- \\
$I^{2}$-World~\cite{supp-i2world} & Occ GT & NR & 47.62 & 38.58 & 32.98 & 39.73 & 54.29 & 49.43 & 45.69 & 49.80 & 37.04 \\
\midrule
RenderWorld~\cite{supp-renderworld} & Camera & NR & 2.83 & 2.55 & 2.37 & 2.58 & 14.61 & 13.61 & 12.98 & 13.73 & -- \\
OccWorld-D~\cite{supp-occworld} & Camera & NR & 11.55 & 8.10 & 6.22 & 8.62 & 18.90 & 16.26 & 14.43 & 16.53 & -- \\
OccLLaMA~\cite{supp-occllama} & Camera & NR & 10.34 & 8.66 & 6.98 & 8.66 & 25.81 & 23.19 & 19.97 & 22.99 & -- \\
PreWorld~\cite{supp-preworld} & Camera & NR & 12.27 & 9.24 & 7.15 & 9.55 & 23.62 & 21.62 & 19.63 & 21.62 & -- \\
Occ-LLM~\cite{supp-occllm} & Camera & NR & 11.28 & 10.21 & 9.13 & 10.21 & 27.11 & 24.07 & 20.19 & 23.79 & -- \\
DFIT-OccWorld~\cite{supp-dfit} & Camera & NR & 13.38 & 10.16 & 7.96 & 10.50 & 19.18 & 16.85 & 15.02$^{\dagger}$ & 17.02 & -- \\
OccTENS-F~\cite{supp-occtens} & Camera & NR & 17.17 & 10.38 & 7.82 & 11.79 & 27.60 & 25.14 & 20.33 & 24.35 & -- \\
SparseWorld~\cite{supp-sparseworld} & Camera & NR & 14.93 & 13.15 & 11.51 & 13.20 & 22.96 & 22.10 & 21.05 & 22.03 & 8.00 \\
DOME-STC~\cite{supp-dome} & Camera & NR & 17.79 & 14.23 & 11.58 & 14.53 & 26.39 & 23.20 & 20.42 & 23.33 & 2.75 \\
$I^{2}$-World-STC~\cite{supp-i2world} & Camera & NR & 21.67 & 18.78 & 16.47 & 18.97 & 30.55 & 28.76 & 26.99 & 28.77 & 4.21 \\
DOME-F~\cite{supp-dome} & Camera & NR & 24.12 & 17.41 & 13.24 & 18.25 & 35.18 & 27.90 & 23.44 & 28.84 & -- \\
DTT~\cite{supp-dtt} & Camera & NR & 24.87 & 18.30 & 15.63 & 19.60 & 38.98 & 37.45 & 31.89 & 36.11 & -- \\
COME~\cite{supp-come} & Camera & NR & 26.56 & 21.73 & 18.49 & 22.26 & 48.08 & 43.84 & 40.28 & 44.07 & -- \\
SparseWorld-TC-Large$^*$~\cite{supp-sparseworldtc} & Camera & Y & 32.76 & 29.62 & 27.28 & 29.89 & 55.28 & 53.56 & 51.71 & 53.52 & 2.08 \\
GEM~\cite{supp-gem} & Camera & NR & 15.71 & 13.62 & 11.46 & 13.60 & 25.56 & 24.03 & 21.86 & 23.82 & -- \\
GEM (LiDAR init.)~\cite{supp-gem} & Camera+LiDAR & NR & 18.66 & 15.93 & 13.02 & 15.87 & 31.56 & 28.94 & 25.42 & 28.64 & -- \\
\midrule
\method & Camera+LiDAR & N & 28.45 & 25.27 & 22.74 & 25.49 & 46.49 & 43.04 & 39.72 & 43.08 & \multirow{2}{*}{9.21} \\
\textbf{\method} & Camera+LiDAR & Y & \textbf{37.91} & \textbf{33.25} & \textbf{29.47} & \textbf{33.54} & \textbf{62.72} & \textbf{57.30} & \textbf{52.11} & \textbf{57.38} &  \\
\bottomrule
\end{tabular}
\par\smallskip
{\footnotesize $*$: DINOv3-Base; $\dagger/\ddagger$: transcription and source-average notes below.}
\end{evidencetable}

SparseWorld-TC uses GT future ego trajectories; \method uses predicted waypoints, with GT transforms used for grid readout.
The main forecasting and planning tables evaluate the same checkpoint; the camera mask specifies the occupancy evaluation region.
The main table includes both \method evaluation protocols: CM=N uses the fourth complete validation record of the resize-corrected run on 4,219 origins (25.49 mean mIoU and 43.08 mean geometric IoU), while CM=Y uses the recorded masked checkpoint (33.54 mean mIoU and 57.38 mean IoU).
All mIoU and geometric IoU values in the CM=N row come from the same evaluation record.
The separate local-rigidity continuation (25.60 mean mIoU) is reported in the matched training comparison; it is not combined with the earlier record's geometric scores.
The state-of-the-art statement refers to the highest reported future-average mIoU and IoU among the sensor-input systems compared in the table, with our camera-mask evaluation stated explicitly.

CM=Y identifies verified camera-mask use for \method and the public SparseWorld-TC evaluator.
NR indicates that mask use has not been verified here, including both GEM variants, and does not mean that masking is disabled.
GEM's two occupancy rows and its planning row follow Tables~1 and~2 of its original paper; LiDAR initialization is retained as a distinct input setting.
The reported \method throughput is 9.21 FPS on one RTX 4090, supplied by the project owner.
The table shares this model-level throughput across the two protocol rows rather than presenting it as two independent timing measurements.
Prior FPS values retain their source hardware and timing conventions.

The $\dagger$ cells correct transcription discrepancies using the original papers: RenderWorld average mIoU is 20.80, Occ-LLM average IoU is 32.52, and DFIT-OccWorld 3\,s IoU is 15.02.
The $\ddagger$ cells retain UniScene's published average mIoU/IoU of 31.76/34.84, although the listed horizons average to 30.01/33.38.
Complete source URLs, original values, and method coverage are archived with the manuscript tables.

\section{Additional Qualitative Results}
Figure~\ref{sfig:full-scenes} shows two additional full-scene comparisons.
Each scene uses GT, SparseWorld, and \method rows, with the current scene followed by future predictions across the columns.
These examples extend the main-paper visualizations to different scene layouts and traffic configurations.

\begin{evidencefigure}
\centering\includegraphics[width=\textwidth]{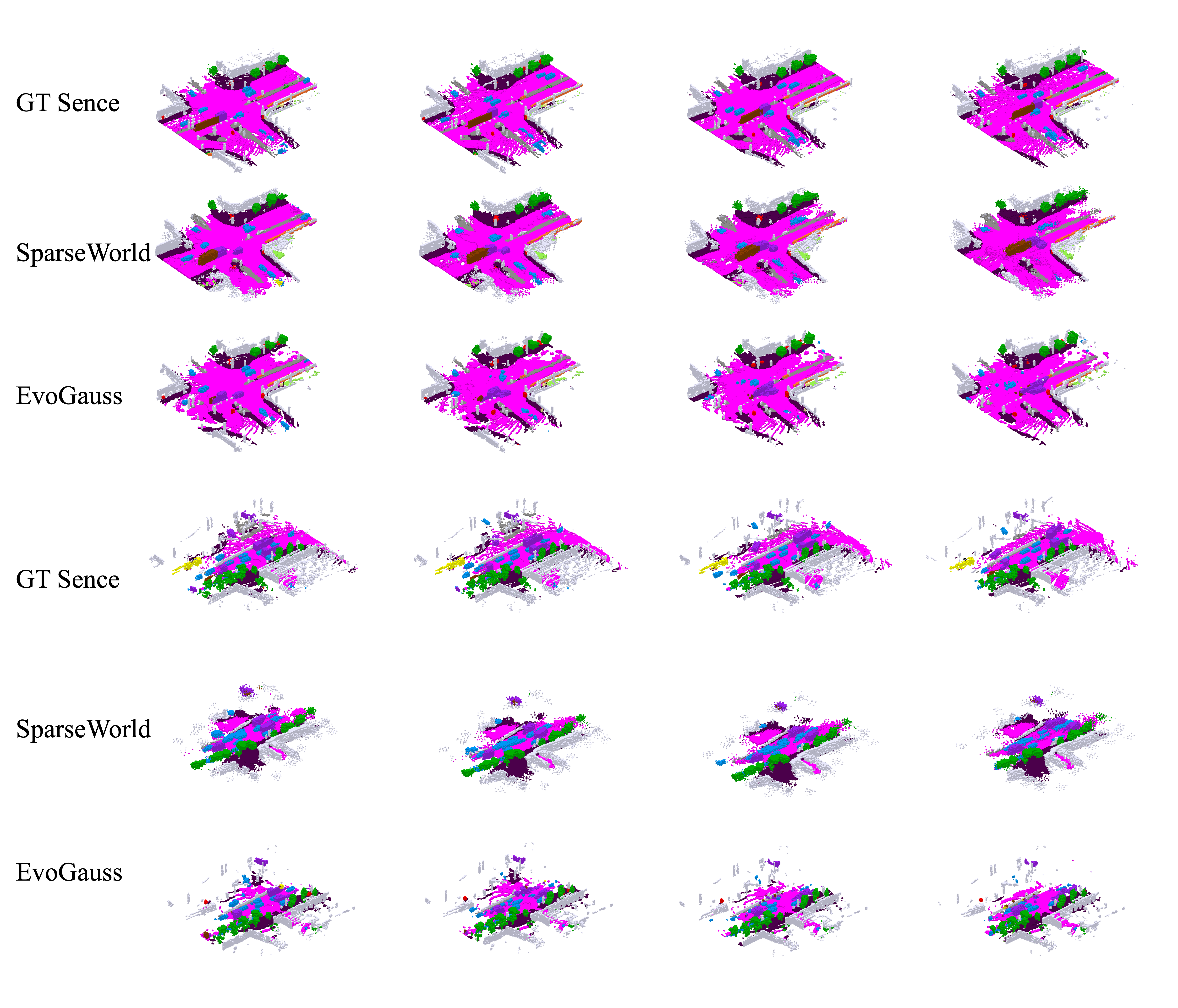}
\caption{Additional full-scene semantic occupancy visualizations. Each three-row group compares GT, SparseWorld, and \method for one scene. Columns progress from the current scene to future predictions, using the same semantic color convention across methods.}
\label{sfig:full-scenes}
\end{evidencefigure}


\end{document}